\documentclass[hidelinks,onefignum,onetabnum]{siamart251216}
\usepackage{lmodern}
\usepackage{amsmath,amssymb,mathtools}
\usepackage{microtype}
\usepackage{graphicx}
\usepackage{hyperref}
\usepackage{cleveref}
\usepackage{xcolor}
\usepackage{tikz}
\usetikzlibrary{arrows.meta,shapes.geometric,decorations.pathreplacing,calc}
\usepackage{pgfplots}
\pgfplotsset{compat=1.18}

\newcommand{\R}{\mathbb R}
\newcommand{\ip}[2]{\langle #1,#2\rangle}
\newcommand{\norm}[1]{\lVert #1\rVert}
\newcommand{\diam}{\operatorname{diam}}
\newcommand{\conv}{\operatorname{conv}}
\newcommand{\tr}{\operatorname{tr}}
\newcommand{\Reg}{\mathcal R}
\newcommand{\W}{\mathcal W}
\newcommand{\one}{\mathbf 1}
\newcommand{\Bs}{B^\star}
\newcommand{\cs}{c^\star}
\newcommand{\hs}{h^\star}
\DeclareMathOperator*{\argmin}{arg\,min}
\newsiamremark{remark}{Remark}
\Crefname{subsection}{Section}{Sections}
\Crefname{remark}{Remark}{Remarks}
\Crefname{appendix}{Appendix}{Appendices}
\numberwithin{equation}{section}

\title{Minimax regret and uniqueness of optimal stepsizes for projected
online gradient descent\thanks{\textbf{Funding.} E. Meunier is supported by a FRIA grant (``TANGO'') allocated by the F.R.S-FNRS. J. M. Hendrickx is supported by the ARC project
``SIDDARTA'' (UCLouvain) as well as the F.R.S.-FNRS
project ``InterpoControl''.}}

\author{Erwan Meunier\thanks{ICTEAM Institute, UCLouvain, Louvain-la-Neuve,
Belgium (\email{erwan.meunier@uclouvain.be}, \email{julien.hendrickx@uclouvain.be}).}
\and Julien M. Hendrickx\footnotemark[2]}

\headers{Minimax regret and optimal OGD stepsizes}{E. Meunier and J. M. Hendrickx}

\ifpdf
\hypersetup{
  pdftitle={Minimax regret and uniqueness of optimal stepsizes for projected online gradient descent},
  pdfauthor={E. Meunier and J. M. Hendrickx}
}
\fi

\begin{document}
\maketitle

\begin{abstract}
Projected online gradient descent (OGD) attains the smallest
worst-case static regret among deterministic projected span methods.
We prove this result for a known horizon \(T\) when the adversary
supplies the initial point and a compact convex domain of diameter
at most \(D\) in any finite dimension. Each loss is \(\mu\)-strongly
convex (\(\mu\ge0\)), and each observed subgradient has norm at most
\(L\). The exact minimax value is the minimum of the usual regret
bound over stepsizes \(1/(c+\mu t)\), with \(c\ge0\) and \(c+\mu>0\).
One box gives the matching lower bound even when the learner uses
the domain and the full losses to choose its coefficients.
If the adversary observes each play, the lower bound holds for
every realization of a randomized projected span method.
Among methods that subtract a fixed linear combination of observed
gradients from the current iterate before projection, optimality
forces the first \(T-1\) updates to coincide with OGD. Allowing
combinations of past iterates yields other optimal methods for
\(T\ge3\). A single OGD schedule is optimal at every horizon if and
only if \(\mu D/L\ge\pi/\sqrt6\). Below this threshold, for each
fixed \(\mu>0\) we give a horizon-independent schedule whose
worst-case regret exceeds the minimax value by at most \(O(T^{-2})\). For \(\mu=0\) the minimax value is
\(DL\sqrt T\), and we give the exact worst-case regret for every
positive constant step.
\end{abstract}



\section{Introduction}\label{sec:intro}

Projected online gradient descent (OGD) plays \(x_t\) in a compact convex
set \(K\), receives a loss \(f_t\) and a subgradient
\(g_t\in\partial f_t(x_t)\), and updates
\[
 x_{t+1}=\Pi_K(x_t-\eta_t g_t).
\]
Here \(\Pi_K\) denotes Euclidean projection. Suppose the horizon
\(T\) is known, \(\diam(K)\le D\), and \(\norm{g_t}\le L\) for all
\(t=1,\ldots,T\). For convex losses and constant step \(h>0\), the
standard bound on static regret \cite{Hazan2022,Zinkevich2003} is
\begin{equation}\label{eq:textbook}
 \Reg_T\le \frac{D^2}{2h}+\frac{hTL^2}{2}.
\end{equation}
The right-hand side is minimized at \(h_\star=D/(L\sqrt T)\). Could
another step have smaller worst-case regret? Whenever \(x_t-hg_t\)
lies outside \(K\), projecting it onto \(K\) strictly reduces its
distance to every comparator in \(K\). The proof of
\eqref{eq:textbook} ignores this reduction. A larger step might
therefore perform better than the bound suggests.

Can a method that uses past gradients and iterates improve on
\(DL\sqrt T\)? If this value is optimal, which updates attain it? Start at the origin
in the cube \([0,D/\sqrt T]^T\) and take \(f_t(x)=-L(x)_t\), where
\((x)_t\) denotes coordinate \(t\). A method that moves only along
previously observed coordinates plays zero in coordinate \(t\) at round
\(t\). Against the opposite corner every schedule incurs precisely
\(DL\sqrt T\) on this instance. To distinguish two schedules by their
worst-case regret, we must find an instance on which one of them
loses more.

For \(\mu\)-strongly convex losses, including \(\mu=0\), consider
\begin{equation}\label{eq:family}
 h_t(c)=\frac{1}{c+\mu t},\qquad
 U_T(c)=\frac{cD^2}{2}+\frac{L^2}{2}\sum_{t=1}^T h_t(c),
\end{equation}
where \(c\ge0\) and \(c>0\) if \(\mu=0\).
The usual telescoping argument gives \(\Reg_T\le U_T(c)\).
The family contains every positive constant step when \(\mu=0\) and the
harmonic schedule \(1/(\mu t)\) at \(c=0\) when \(\mu>0\)
\cite{HazanAgarwalKale2007}. Write \(\cs\) for the minimizer of \(U_T\),
\(\hs=h(\cs)\), and \(\Bs=U_T(\cs)\).

The adversary chooses the dimension, \(K\) and \(x_1\in K\).
We bound only the selected subgradient at each play. In this
setting we prove two main results.
\begin{itemize}
\item The minimax value is \(\Bs\) among methods that project an
affine combination of past iterates plus a linear combination of
observed gradients (\cref{thm:minimax}). Even a learner that knows
\(K\) and uses the full losses revealed so far to choose the
coefficients faces the same lower bound on a fixed box.
\item Suppose instead that every update has the form
\(x_{t+1}=\Pi_K(x_t-\sum_{k\le t}h_{t,k}g_k)\), with all
\(h_{t,k}\) fixed before the instance is chosen. Optimality forces \(h_{t,t}=\hs_t\)
and \(h_{t,k}=0\) for \(k<t\) in each round \(t<T\)
(\cref{thm:unique}). The last update affects no played point.
Replacing \(x_t\) by an affine combination of the iterates admits
other optimal methods for \(T\ge3\) (\cref{prop:mix}).
\end{itemize}
We also ask what happens when the stepsizes differ from the optimal
schedule. For \(\mu=0\), the bound \eqref{eq:textbook} is sharp exactly
for \(h\in[D/(LT),D/L]\). Outside this interval the worst cases are
realized on a segment for small steps and a well-chosen triangle for large ones
(\cref{thm:constant}). Near \(h_\star\), rescaling all steps has a
quadratic cost, whereas increasing one step can have a linear cost.

\subsection{Related work}

\emph{Online games.}
For a linear game on a Euclidean ball of diameter \(D\) in
dimension at least three, Abernethy et al.\
\cite[Section~4.2, Theorem~6]{AbernethyEtAl2008} obtain the value
\(D(\sum_t G_t^2)^{1/2}/2\) under gradient bounds \(G_t\). The learner chooses its
first point and may use the geometry of the ball. Our convex value is
twice theirs for \(G_t=L\). The domain, initialization and learner class
all change in this comparison. \Cref{rem:span} illustrates the effect
of allowing plays outside the projected span. For an unconstrained quadratic game with
curvatures \(\sigma_t\) and a restriction on the distance to the
minimizer of past losses, their Theorem~10 gives the minimax static regret
\(\sum_t G_t^2/(2\sum_{j\le t}\sigma_j)\).
For \(\sigma_t=\mu>0\) and \(G_t=L\), this coincides with our value
when \(\cs=0\).

\emph{Choosing stepsizes.}
Bartlett, Hazan, and Rakhlin \cite[Section~3]{BartlettHazanRakhlin2007}
apply OGD to regularized losses with inverse steps equal to cumulative
curvature plus cumulative regularization. With constant curvature
\(\mu\), a penalty \(c\norm{x-x_1}^2/2\) in the first round and none
thereafter, the penalty gradient vanishes at the first play and the
updates reduce to \eqref{eq:family}. Our question is whether optimizing
this family gives an exact guarantee against methods outside the family.
For a constant step \(h\) and a gradient bound \(G\), Streeter and
McMahan \cite[Section~2.2]{StreeterMcMahan2010} give two examples
on \([0,D]\) starting at zero. With \(D/(2T)\le Gh\le D\), the
loss \(-Gx\) repeated at every round gives regret at least
\(D^2/(4h)\). For the loss \(G|x-\epsilon|\), with
\(0<\epsilon<Gh\le D\), the iterates alternate between \(0\) and \(Gh\),
giving \(G^2hT/2\) for even \(T\). \Cref{thm:constant} gives the
exact worst case for every \(h>0\) and every \(T\).

\emph{Dual averaging and regularized leaders.}
Dual averaging accumulates subgradients before computing the next
iterate \cite{Nesterov2009,Xiao2010}. McMahan
\cite{McMahan2011,McMahan2017} relates this approach to
follow-the-regularized-leader (FTRL) and mirror descent.
Applied to the quadratic lower models in \Cref{sec:models},
FTRL has the same upper bound \(U_T(c)\) as OGD.
We show that at \(c=\cs\) this bound is minimax and that even
history-dependent mixtures of the two proposals before projection
attain it (\cref{prop:mix}).

\emph{Worst-case analysis.}
Performance estimation formulates the worst case of a given method as
an optimization problem \cite{DroriTeboulle2014,TaylorHendrickxGlineur2017}.
For OGD, Weibel et al.\ \cite[Appendix~C.2, Lemma~C.3]{WeibelEtAl2026}
derive the constant-step upper certificate and report numerical evidence
of tightness at \(h_\star\). Jakob and Iannelli \cite{JakobIannelli2025}
use integral quadratic constraints to automatically bound regret for
smooth strongly convex losses. We establish tightness by constructing
instances that attain the bounds. The cube instance above adapts the
span construction of Drori and Teboulle
\cite[Theorem~A.1]{DroriTeboulle2016}. To prove uniqueness we need a
second domain on which projection exposes an excessive step.
\Cref{app:pep} gives the exact performance estimation problem (PEP)
and relates its dual to the regret identity used below.

\section{The online game}\label{sec:setting}

\subsection{Instances and feedback}
Fix an integer \(T\ge1\) and parameters \(D,L>0\) and
\(\mu\ge0\), all known to the learner. The adversary may choose any
integer \(d\ge1\), any nonempty compact convex set \(K\subset\R^d\)
with \(\diam(K)\le D\), and any initial point \(x_1\in K\).
We use the Euclidean norm and write \(\kappa=\mu D/L\).

For every \(t\in\{1,\ldots,T\}\), after the learner plays \(x_t\in K\),
the adversary reveals a loss \(f_t:\R^d\to\R\) and selects
\(g_t\in\partial f_t(x_t)\) with \(\norm{g_t}\le L\).
For each \(t\), the function \(f_t-\mu\norm{\cdot}^2/2\) must be convex.
Thus for all \(t\) and every \(v\in K\),
\begin{equation}\label{eq:model}
 f_t(x_t)-f_t(v)
 \le \ip{g_t}{x_t-v}-\frac{\mu}{2}\norm{x_t-v}^2.
\end{equation}
Equality holds for the quadratic loss
\begin{equation}\label{eq:quad}
 f_t(y)=\ip{g_t}{y-x_t}+\frac{\mu}{2}\norm{y-x_t}^2.
\end{equation}
The bound \(\norm{g_t}\le L\) applies only to the selected
subgradient. For \(\mu=0\) the affine loss \eqref{eq:quad} is
\(L\)-Lipschitz everywhere. For \(\mu>0\) its gradient
\(g_t+\mu(y-x_t)\) can have norm greater than \(L\) elsewhere
in \(K\). Requiring every loss to be \(L\)-Lipschitz throughout
\(K\) gives a different game. We bound its value in \Cref{sec:lip}.

The static regret and the worst-case regret of a method \(M\) are
\[
 \Reg_T=\max_{v\in K}\sum_{t=1}^T [f_t(x_t)-f_t(v)],\qquad
 \W_T(M)=\sup_{\text{admissible instances}}\Reg_T.
\]
Here an admissible instance consists of \(d,K,x_1\) and the pairs
\((f_t,g_t)_{t=1}^T\) satisfying the conditions above at the points
played by \(M\). We write \(u\) for a best static comparator.
Any \(v\in K\) gives a lower bound on \(\Reg_T\) by evaluation
at \(v\).
For a deterministic learner, even an instance constructed one round
at a time can be fixed before play. Run the construction once and
record the losses and selected subgradients. Replaying this sequence
from the same initial point reproduces every iterate by induction.

\subsection{Two classes of projected methods}\label{sec:classes}
\begin{definition}[Projected span method]\label{def:span}
At round \(t\) a projected span method computes
\begin{equation}\label{eq:span}
 x_{t+1}=\Pi_K(z_t),\qquad
 z_t=\sum_{j=1}^t a_{t,j}x_j-\sum_{k=1}^t h_{t,k}g_k,\qquad
 \sum_{j=1}^t a_{t,j}=1.
\end{equation}
The coefficients are real and may depend on \(K\), the known
parameters and the entire history \((x_j,f_j,g_j)_{j\le t}\).
Unless stated otherwise, the rule for choosing them is deterministic.
\end{definition}

The restriction concerns the point \emph{before} projection.
Knowing \(K\) may help the learner choose the coefficients, but
cannot supply a new direction in \eqref{eq:span}. Momentum, for
instance, gives \(z_t=x_t+\beta(x_t-x_{t-1})-\eta g_t\).
For fixed coefficients the affine condition makes the update
independent of the choice of origin.

\begin{definition}[Prescribed POFOM]\label{def:pofom}
A prescribed projected online first-order method (POFOM) is specified
by a lower triangular matrix \(H=(h_{t,k})\) fixed as a function
of \(T,D,L,\mu\) alone, before the adversary chooses the instance.
It subtracts a linear combination of observed gradients from \(x_t\)
and projects the result,
\begin{equation}\label{eq:pofom}
 x_{t+1}=\Pi_K\left(x_t-\sum_{k=1}^t h_{t,k}g_k\right).
\end{equation}
An OGD schedule is the special case \(H=\operatorname{diag}(\eta)\)
with \(\eta_t>0\). We write \(\W_T(H)\) and \(\W_T(\eta)\) for these
methods, and \(h\one\) for the constant schedule with step \(h\).
\end{definition}

Both classes use one projection per round and can reuse every past
gradient. A prescribed POFOM must start each step at \(x_t\)
and fix the gradient coefficients in advance. Choosing \(\eta_t\)
from \(\norm{g_t}\) relaxes the second restriction. Lazy projection,
\(x_{t+1}=\Pi_K(x_1-h\sum_{k\le t}g_k)\), relaxes the first by
starting from \(x_1\) at every round. This is Euclidean dual
averaging with a fixed stepsize, or equivalently FTRL on the
linearized losses with penalty \(\norm{x-x_1}^2/(2h)\).
We examine the two relaxations in \Cref{sec:beyond,sec:models}.

Only the first \(T-1\) updates affect the regret. We include the
formal last update when an identity involves \(x_{T+1}\).
We will use the characterization
\begin{equation}\label{eq:projchar}
 y=\Pi_K(z)\quad\Longleftrightarrow\quad
 y\in K\ \text{ and }\ \ip{z-y}{v-y}\le0\quad(v\in K).
\end{equation}
For a convex hull it suffices to check the generators.

\section{Minimax regret}\label{sec:minimax}

Recall that \(\cs\) minimizes \(U_T\) in \eqref{eq:family} over
\(c\ge0\) with \(c+\mu>0\), that \(\hs=h(\cs)\), and that
\(\Bs=U_T(\cs)\).

\begin{theorem}\label{thm:minimax}
For all \(T\ge1\) and \(\mu\ge0\),
\begin{equation}\label{eq:minimax}
 \inf_M\W_T(M)=\inf_H\W_T(H)
 =\inf_{\eta\in(0,\infty)^T}\W_T(\eta)
 =\W_T(\hs)=\Bs,
\end{equation}
where \(M\) ranges over deterministic projected span methods and
\(H\) over prescribed POFOMs. One box, initial point and rule for
choosing losses force \(\Reg_T\ge\Bs\) for all coefficients in
\eqref{eq:span}, even if they depend on \(K\) and the full losses
revealed so far. If the adversary observes each play before choosing
the loss, this also holds for every realization of a randomized method
of the form \eqref{eq:span}.
\end{theorem}

The same optimization problem determines both the steps of OGD and
the side lengths of the box. We derive this correspondence first
and complete the proof in \Cref{sec:proofmin}.

\subsection{Choosing the steps and the side lengths}
Consider a box with side lengths \(v_1,\ldots,v_T\ge0\). Its
squared diameter is \(\sum_t v_t^2\). Suppose the learner starts
at zero and traverses side \(t\) at round \(t\), with
\(g_t=-Le_t\) where \(e_t\) is the \(t\)th coordinate vector. Compare
with the opposite corner \(v\) using the quadratic losses
\eqref{eq:quad}. Coordinate \(j\) gives a linear gain \(Lv_j\)
only at round \(j\). The comparator has coordinate \(v_j\) from the start,
while the learner has coordinate zero through round \(j\).
Their squared distance includes \(v_j^2\) in each of the first
\(j\) rounds. Summing gives
\(\Phi(v)=\sum_{j=1}^T(Lv_j-\mu jv_j^2/2)\).
This calculation suggests how to choose the box.
\Cref{lem:box} will handle learners that take a different path.

\begin{lemma}\label{lem:cstar}
The function \(U_T\) has a unique minimizer \(\cs\).
It is zero precisely when \(\mu>0\) and
\(\kappa^2\ge\sum_{t=1}^T t^{-2}\).
The vector \(s\) with \(s_t=L\hs_t=L/(\cs+\mu t)\) satisfies
\begin{equation}\label{eq:side}
 \norm{s}\le D,\qquad \cs(D^2-\norm{s}^2)=0,
\end{equation}
and
\begin{equation}\label{eq:Bphi}
 \Bs=\max_{\substack{v\ge0\\\norm{v}\le D}}
 \sum_{t=1}^T\left(Lv_t-\frac{\mu t}{2}v_t^2\right)
 =\sum_{t=1}^T\left(Ls_t-\frac{\mu t}{2}s_t^2\right).
\end{equation}
\end{lemma}

\begin{proof}
The derivative \(U_T'(c)=(D^2-L^2\sum_t h_t(c)^2)/2\)
is strictly increasing and tends to \(D^2/2\). At the left endpoint
it tends to \(-\infty\) for \(\mu=0\), and for \(\mu>0\) its sign
gives the stated threshold. This proves \eqref{eq:side}.

To maximize \(\Phi\), use \(c\) as the multiplier for
\((\norm v^2-D^2)/2\le0\). Completing the square in each
coordinate gives
\begin{equation}\label{eq:squares}
 U_T(c)-\Phi(v)=
 \frac c2(D^2-\norm v^2)+
 \frac12\sum_{t=1}^T(c+\mu t)\bigl(v_t-Lh_t(c)\bigr)^2 .
\end{equation}
Both terms are nonnegative for a feasible box. At \(c=\cs\) and
\(v=s\), \eqref{eq:side} makes the first term zero and the choice
of \(s_t\) makes every square zero. This proves \eqref{eq:Bphi}.
\end{proof}

\begin{figure}[tbp]
\centering
\begin{tikzpicture}
\definecolor{bluek}{HTML}{1165A0}
\definecolor{redk}{HTML}{BB451B}
\definecolor{greenk}{HTML}{008461}
\definecolor{purplek}{HTML}{8C4B95}
\pgfplotsset{every axis/.append style={
    scale only axis, width=.364\textwidth,height=.247\textwidth,
    tick label style={font=\scriptsize},label style={font=\footnotesize},
    legend style={font=\scriptsize,draw=none,fill=none},
    legend cell align=left,major tick length=2pt,axis line style={black!65}}}
\begin{axis}[name=left,xmin=1,xmax=20,ymin=0,ymax=.8,
    xlabel={Round $t$},ylabel={$Lh^\star_t/D$},
    xtick={1,5,10,15,20},ytick={0,.2,.4,.6,.8},
    legend style={at={(.97,.99)},anchor=north east}]
\addplot[black,thick,mark=*,mark size=0.7pt] table[x=t,y=flat] {steps.dat};
\addlegendentry{$\kappa=0$}
\addplot[greenk,thick,mark=+,mark size=1pt] table[x=t,y=k01] {steps.dat};
\addlegendentry{$\kappa=0.1$}
\addplot[bluek,thick,mark=square*,mark size=.8pt] table[x=t,y=k03] {steps.dat};
\addlegendentry{$\kappa=0.3$}
\addplot[redk,thick,mark=triangle*,mark size=1.1pt] table[x=t,y=k1] {steps.dat};
\addlegendentry{$\kappa=1$}
\addplot[purplek,thick,mark=diamond*,mark size=1pt] table[x=t,y=k3] {steps.dat};
\addlegendentry{$\kappa=3$}
\end{axis}
\begin{axis}[at={(left.south east)},anchor=south west,xshift=.138\textwidth,
    xmode=log,xmin=1,xmax=10000,ymin=0,ymax=1.25,xtick={1,10,100,1000,10000},
    xlabel={Horizon $T$},ylabel={$B^\star/(DL\sqrt T)$},
    ytick={0,.25,.5,.75,1,1.25}]
\addplot[black,thick] table[x=T,y=flat] {values.dat};
\addplot[greenk,thick] table[x=T,y=k01] {values.dat};
\addplot[bluek,thick] table[x=T,y=k03] {values.dat};
\addplot[redk,thick] table[x=T,y=k1] {values.dat};
\addplot[purplek,thick] table[x=T,y=k3] {values.dat};
\addplot[greenk,densely dashed,forget plot] table[x=T,y=h01] {values.dat};
\addplot[bluek,densely dashed,forget plot] table[x=T,y=h03] {values.dat};
\addplot[redk,densely dashed,forget plot] table[x=T,y=h1] {values.dat};
\end{axis}
\end{tikzpicture}
\caption{Optimal steps and regret in dimensionless units. Left, the
steps for \(T=20\). Right, the value from \eqref{eq:family} at \(\cs\),
divided by the convex benchmark. Dashed curves give the harmonic
bound for \(\kappa=0.1,0.3,1\) where visible. For \(\kappa=3\) the
harmonic schedule is optimal at every horizon.}
\label{fig:schedule}
\end{figure}
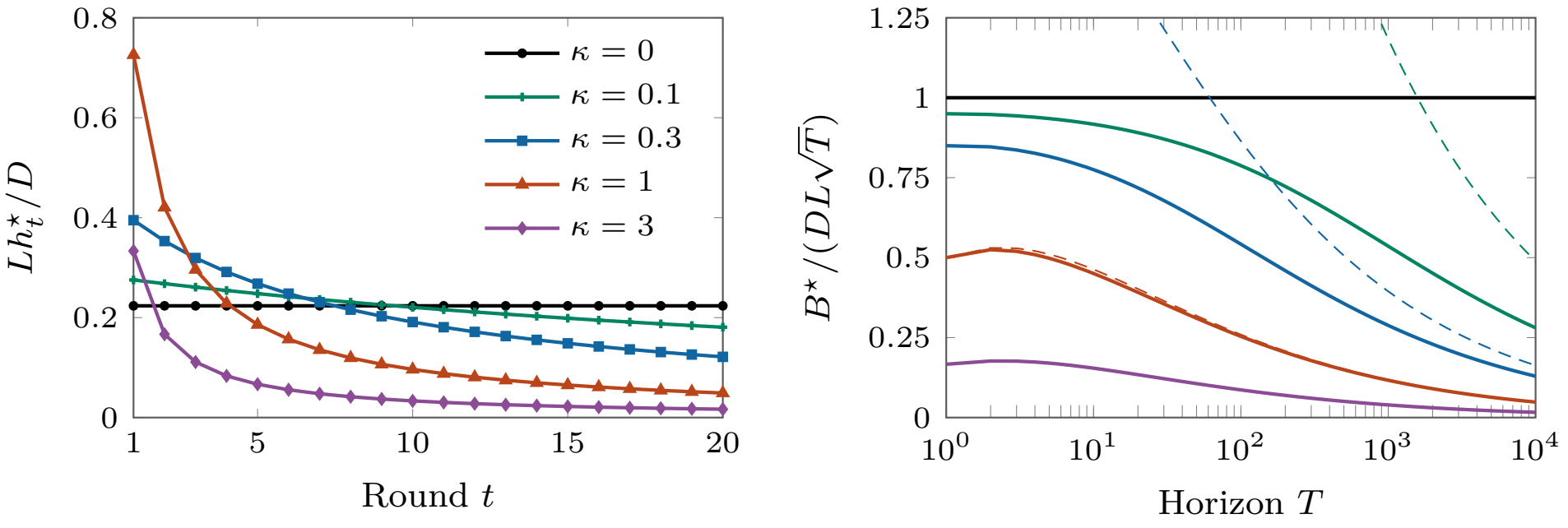

For \(\mu=0\), \(\cs=L\sqrt T/D\), \(\hs_t=h_\star\), and
\(\Bs=DL\sqrt T\). For \(\cs=0\), \(\hs_t=1/(\mu t)\) and
\(\Bs=L^2\sum_{t=1}^T t^{-1}/(2\mu)\).
Whenever \(\cs>0\), including when \(\mu=0\), \eqref{eq:side}
characterizes it as the unique positive solution of
\begin{equation}\label{eq:shift}
 L^2\sum_{t=1}^T \frac{1}{(c+\mu t)^2}=D^2.
\end{equation}
For \(\mu>0\) and \(\cs>0\), the left-hand side decreases from
above \(D^2\) at \(c=0\) to below \(D^2\) at \(c=L\sqrt T/D\).
We use bisection on this interval for \cref{fig:schedule}.

\subsection{The upper bound and its equality conditions}
The next identity holds for arbitrary vectors \(g_t\), of any norm.
This lets us compare two trajectories driven by the same vectors
in \cref{prop:adaptive}. We use the feedback assumptions of
\Cref{sec:setting} only when passing from the identity to regret.

\begin{samepage}
\begin{lemma}\label{lem:identity}
Let \(x_1\in K\), \(g_t\in\R^d\), \(\eta_t>0\), and
\(x_{t+1}=\Pi_K(x_t-\eta_t g_t)\) for \(1\le t\le T\). Set \(a_t=1/\eta_t\) and
\(r_t=x_t-\eta_t g_t-x_{t+1}\). For every \(v\in K\),
\begin{equation}\label{eq:identity}
\begin{aligned}
 &\sum_{t=1}^T\left(\ip{g_t}{x_t-v}-\frac{\mu}{2}\norm{x_t-v}^2\right)\\
 &\quad=\frac{a_1-\mu}{2}\norm{x_1-v}^2
       +\frac12\sum_{t=2}^T(a_t-a_{t-1}-\mu)\norm{x_t-v}^2\\
 &\qquad\quad+\frac12\sum_{t=1}^T\eta_t\norm{g_t}^2-S_T(v),
\end{aligned}
\end{equation}
where the nonnegative remainder is
\[
 S_T(v)=\frac{a_T}{2}\norm{x_{T+1}-v}^2+
 \sum_{t=1}^T a_t\left(\frac12\norm{r_t}^2+
 \ip{r_t}{x_{t+1}-v}\right).
\]
\end{lemma}
\end{samepage}
\begin{proof}
Expand the squared norms of the two sides of
\(x_t-v-\eta_t g_t=x_{t+1}-v+r_t\), multiply by \(a_t/2\), and sum.
The first squared distance has coefficient \(a_1/2\), the others
\((a_t-a_{t-1})/2\) for \(2\le t\le T\). Subtracting the curvature
terms gives \eqref{eq:identity}. Each inner product in \(S_T(v)\)
is nonnegative by \eqref{eq:projchar}.
\end{proof}

Now let the \(g_t\) be the selected subgradients.
For \(\eta_t=h_t(c)\), we have \(a_1-\mu=c\) and
\(a_t-a_{t-1}=\mu\) for \(t\ge2\). Thus only the initial distance
remains. Taking \(v=u\) and applying \eqref{eq:model} gives
\begin{equation}\label{eq:upper}
 \begin{aligned}
 \Reg_T
 &\le\sum_t\left(\ip{g_t}{x_t-u}-\frac\mu2\norm{x_t-u}^2\right)\\
 &=\frac c2\norm{x_1-u}^2
   +\frac12\sum_t h_t(c)\norm{g_t}^2-S_T(u)\\
 &\le\frac{cD^2}{2}+\frac{L^2}2\sum_t h_t(c)=U_T(c).
 \end{aligned}
\end{equation}
The last step uses \(\norm{x_1-u}\le D\), \(\norm{g_t}\le L\) and
\(S_T(u)\ge0\).
Equality holds throughout exactly when \eqref{eq:model} is tight at
\(u\) on every round, all gradients have norm \(L\), the initial distance
is \(D\) if \(c>0\), and every unprojected step lands in \(K\) with
\(x_{T+1}=u\). We use these conditions in \Cref{sec:constant}.

\begin{figure}[!b]
\centering
\begin{tikzpicture}[font=\footnotesize,line cap=round,line join=round]
\definecolor{boxtarget}{HTML}{007458}
\definecolor{boxstep}{HTML}{125D98}
\definecolor{boxerr}{HTML}{BC4216}
\tikzset{
  boxcoords/.style={x={(1.86cm,0cm)},y={(1.00cm,1.03cm)},z={(0cm,2.1cm)}},
  edge/.style={draw=black!53,thin},
  move/.style={boxstep,line width=1.15pt,-{Stealth[length=2.2mm]},shorten >=2pt},
  endpoint/.style={circle,fill=black,inner sep=0pt,minimum size=3.6pt},
  corner/.style={star,star points=5,star point ratio=2.2,fill=boxtarget,inner sep=0pt,minimum size=8pt}}
\foreach \panel/\offset in {0/0,1/5.93}{
  \begin{scope}[xshift=\offset cm]
    \begin{scope}[boxcoords]
      \coordinate (O) at (0,0,0);
      \coordinate (A) at (1.5,0,0);
      \coordinate (B) at (1.5,1.2,0);
      \coordinate (C) at (0,1.2,0);
      \coordinate (U) at (1.5,1.2,1);
      \coordinate (M) at (.75,0,0);
      \fill[boxstep!5] (O)--(A)--(B)--(C)--cycle;
      \ifnum\panel=1
        \fill[boxerr!10] (M)--(A)--(B)--cycle;
      \fi
      \draw[edge,dashed] (O)--(C)--(B) (C)--(0,1.2,1);
      \draw[edge] (O)--(A)--(B)--(U)--(0,1.2,1)--(0,0,1)--(O)
           (0,0,1)--(1.5,0,1)--(U) (A)--(1.5,0,1);
      \ifnum\panel=0
        \draw[move] (O)--node[midway,below=2pt] {$s_1$} (A);
        \draw[move] (A)--node[midway,right=4pt] {$s_2$} (B);
        \node[endpoint] at (A) {};
        \node[below=2pt] at (A) {$x_2=u_1$};
      \else
        \coordinate (Z) at (1.80,1.68,0);
        \draw[boxerr,dashed,thick] (M)--node[midway,below=1pt] {$q_1$} (A);
        \draw[black!65,thin] (A)--node[midway,right=4pt] {$s_2$} (B);
        \draw[move] (O)--(M);
        \draw[move] (M)--node[pos=.37,above=1pt,sloped,boxstep] {$\rho_2$} (B);
        \draw[boxstep,thick,dashed,-{Stealth[length=2mm]},shorten >=1pt] (B)--(Z);
        \draw[boxerr,thick,-{Stealth[length=1.8mm]},shorten >=2pt]
           (Z) to[bend left=56] node[midway,below=2pt,font=\scriptsize] {$\Pi_K$} (B);
        \node[endpoint,fill=boxstep] at (Z) {};
        \node[above=1pt,boxstep] at (Z) {$z_2$};
        \draw[preaction={draw=white,line width=1.5pt},black!68,line width=.55pt]
            (A)--(1.5,0,1);
        \node[endpoint] at (M) {};
        \node[below=2pt] at (M) {$x_2$};
        \node[circle,draw=black!70,fill=white,inner sep=0pt,minimum size=4pt] at (A) {};
        \node[below=2pt] at (A) {$u_1$};
      \fi
      \draw[move] (B)--node[midway,right=1pt] {$s_3$} (U);
      \node[endpoint] at (O) {};
      \node[endpoint] at (B) {};
      \node[corner] at (U) {};
      \node[below=2pt] at (O) {$x_1=0$};
      \node[above left=1pt,inner sep=1pt,font=\scriptsize] at (B) {$x_3=u_2$};
      \node[above=2pt] at (U) {$x_4=u_3=s$};
    \end{scope}
  \end{scope}
}
\node at (1.98,-.84) {(a) Optimal steps};
\node at (8.19,-.84) {(b) Short first step};
\end{tikzpicture}
\caption{Two OGD schedules on the same box. In (a) the optimal
steps reach successive corners. In (b) the first step leaves
\(q_1=s_1/2\), so the second target is at distance
\(\rho_2=\sqrt{q_1^2+s_2^2}\). The second proposal \(z_2\) goes
past \(u_2\) and projects back to \(x_3=u_2\). Both paths end
at \(s\) after the formal third update.}
\label{fig:box}
\end{figure}
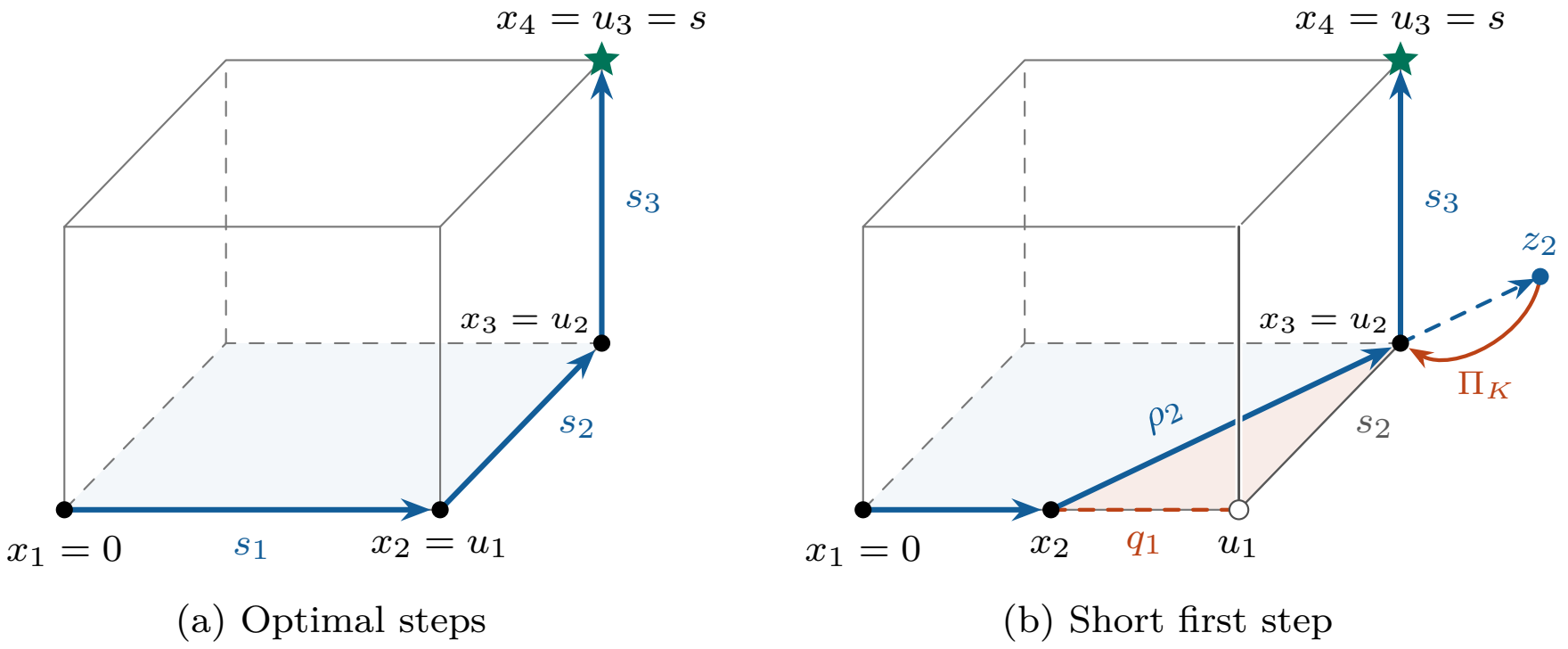

\subsection{How a fixed box forces the lower bound}
How can one box work for \emph{every} stepsize schedule?
For \(\mu=0\) the linear losses in the introduction suffice. For
\(\mu>0\), stopping short of a corner increases the squared distance
to the opposite corner. The quadratic term in \eqref{eq:model}
then reduces the loss difference. We compensate by directing \(-g_t\)
from the current play toward the next corner. This increases the
linear gain by at least the extra penalty. The box and the rule
for choosing the losses are common to all projected span methods.
The resulting sequence of losses can depend on the plays.

\begin{lemma}[Fixed box]\label{lem:box}
Let \(e_1,\ldots,e_T\) be the canonical basis in \(\R^T\) and \(s\)
be as in \cref{lem:cstar}. Set
\[
 K=\prod_{j=1}^T[0,s_j],\qquad x_1=0,\qquad
 u_t=\sum_{j=1}^t s_j e_j,\qquad u_0=0.
\]
For any sequence of updates \eqref{eq:span}, use \eqref{eq:quad} with
\[
 q_{t-1}=\norm{u_{t-1}-x_t},\qquad
 \rho_t=\norm{u_t-x_t},\qquad g_t=L(x_t-u_t)/\rho_t.
\]
This instance is admissible and satisfies
\begin{equation}\label{eq:boxgap}
 \Reg_T-\Bs\ \ge\
 \sum_{t=1}^T q_{t-1}^2
 \left(\frac{L}{\rho_t+s_t}-\frac{\mu}{2}\right)\ge0.
\end{equation}
The right-hand sum is positive if any \(q_{t-1}>0\).
\end{lemma}

\Cref{fig:box} compares two paths on the same box. If the current
play misses \(u_{t-1}\) by \(q_{t-1}\), the next target \(u_t\)
is at distance \(\rho_t=\sqrt{q_{t-1}^2+s_t^2}\).

\begin{proof}
The box has diameter \(\norm{s}\le D\). We show inductively that
\(x_t\) has zero coordinates from \(t\) onward. This holds at \(t=1\).
If it holds through \(t\), the two terms in
\(u_t-x_t=(u_{t-1}-x_t)+s_te_t\) are orthogonal. Thus
\(\rho_t^2=q_{t-1}^2+s_t^2>0\) and \(\norm{g_t}=L\).
For \(j>t\), every vector \(x_k,g_k\) with \(k\le t\) has
\(j\)th coordinate zero. Thus \((z_t)_j=0\) in \eqref{eq:span}.
Since \(K\) is a product of intervals,
\[
 (x_{t+1})_j=\Pi_{[0,s_j]}((z_t)_j)=\Pi_{[0,s_j]}(0)=0
 \qquad (j>t).
\]
This completes the induction.

Compare with \(s=u_T\). The vectors \(u_t-x_t\) and \(s-u_t\)
have disjoint supports. Hence \(\ip{g_t}{x_t-s}=L\rho_t\) and
\(\norm{x_t-s}^2=\rho_t^2+\norm{s-u_t}^2\). By \eqref{eq:quad},
\begin{equation}\label{eq:roundbox}
 f_t(x_t)-f_t(s)
 =L\rho_t-\frac{\mu}{2}\left(q_{t-1}^2+\sum_{j=t}^T s_j^2\right).
\end{equation}
Each \(s_j^2\) occurs in precisely the first \(j\) rounds, as on
the path through the successive targets. Summing \eqref{eq:roundbox} and
subtracting \(\Phi(s)=\Bs\) therefore gives
\[
 \Reg_T-\Bs\ge
 \sum_{t=1}^T\left[L(\rho_t-s_t)-\frac{\mu}{2}q_{t-1}^2\right].
\]
Since \(\rho_t-s_t=q_{t-1}^2/(\rho_t+s_t)\), this proves the first
inequality of \eqref{eq:boxgap}.

It remains to check the sign. We have \(q_0=0\), and for \(\mu=0\)
all coefficients are positive. Suppose \(t\ge2\) and \(\mu>0\).
For \(j<t\), \(0\le(x_t)_j\le s_j\), so
\[
 \rho_t^2=s_t^2+\sum_{j<t}(s_j-(x_t)_j)^2\le\sum_{j\le t}s_j^2.
\]
Now \(s_j=L/(\cs+\mu j)\le L/(\mu j)\). Using \(1/t\le1/2\),
\[
 \rho_t+s_t\le\frac L\mu
 \left(\sqrt{\sum_{j=1}^t j^{-2}}+\frac1t\right)
 \le\frac L\mu\left(\frac{\pi}{\sqrt6}+\frac12\right)
 <\frac{2L}{\mu}.
\]
Thus every nonzero \(q_{t-1}\) contributes strictly positive excess.
\end{proof}

\subsection{Proof and scope of the minimax theorem}\label{sec:proofmin}
\begin{proof}[Proof of \cref{thm:minimax}]
The induction in \cref{lem:box} uses only \eqref{eq:span}.
No choice of coefficients can create a nonzero coordinate beyond
\(t\) at round \(t\), even with access to \(K\) and \(f_1,\ldots,f_t\).
The adversary needs only \(x_t\) to select \(f_t\) at round \(t\).
Thus the lower bound holds for every realization of the coefficients
and hence also in expectation. It covers every prescribed POFOM and
every OGD schedule. Conversely, OGD with steps \(\hs\) belongs to
all three classes and has regret at most \(U_T(\cs)=\Bs\) by
\eqref{eq:upper}. On the box it reaches \(u_t\) after each step.
\end{proof}

\begin{remark}[Leaving the projected span]\label[remark]{rem:span}
On the cube in the introduction, the first gradient is \(-Le_1\).
Starting at zero, \eqref{eq:span} can therefore put \(x_2\) only
on the first coordinate axis. Even knowing \(K\) does not change this restriction.
Playing the center of the cube would move in all coordinates at once.

This freedom improves the worst-case guarantee even when the
adversary still chooses \(K\) and \(x_1\). Suppose \(\mu=0\) and
\(T\ge 10\). Pay at most \(LD\) against \(u\) at \(x_1\), then
take \(x_2\) to be the center of a smallest ball containing \(K\).
The center lies in \(K\), since projecting an exterior center onto
\(K\) would decrease the radius. By Jung's theorem \cite{Jung1901}
this radius is at most \(R=D/\sqrt2\). Starting at \(x_2\), run
OGD with step \(R/(L\sqrt{T-1})\). Using \(\norm{x_2-u}\le R\)
in \eqref{eq:upper} for the remaining rounds gives
\[
 \Reg_T\le LD+LR\sqrt{T-1}
 =LD\bigl(1+\sqrt{(T-1)/2}\bigr)<LD\sqrt T .
\]
Only the choice of \(x_2\) requires leaving the projected span.
\end{remark}

\begin{remark}[Randomization against a fixed instance]\label[remark]{rem:random}
Suppose the adversary fixes the instance before the learner draws
any random coefficients. For \(\mu=0\), the same cube and linear
losses force regret \(DL\sqrt T\) for every realization of a
projected span method. Taking expectations gives the same minimax
value as in \cref{thm:minimax}.

For \(\mu>0\), the rule in \cref{lem:box} observes the plays.
Fixing the losses generated by one realization need not reproduce
the lower bound for another. Likewise, the domain in
\cref{lem:overshoot} depends on \(H\). Our arguments therefore
leave open the expected-regret analogues of \cref{thm:minimax}
for randomized span methods and of \cref{thm:unique} for a randomly
chosen \(H\) in this setting.
\end{remark}

\subsection{Weighted regret for convex losses}\label{sec:weighted}
The cube construction extends to unequal gradient bounds and
weights. Each coordinate then has a side length proportional to
the largest weighted gradient norm allowed on that round.

\begin{corollary}[Weighted regret]\label{cor:weighted}
Suppose \(\mu=0\), \(\norm{g_t}\le M_t\), and the nonnegative
bounds \(M_t\) and positive weights \(w_t\) are known in advance.
Let \(S=(\sum_t w_t^2M_t^2)^{1/2}\).
The minimax value of \(\max_{v\in K}\sum_t w_t[f_t(x_t)-f_t(v)]\)
over projected span methods is \(DS\).
For \(S>0\), OGD attains it with \(\eta_t=Dw_t/S\).
For \(S=0\) every method has worst-case value zero.
\end{corollary}
\begin{proof}
For \(S>0\) apply \cref{lem:identity} with constant step \(D/S\)
to \(w_t g_t\). The bound is \(DS\). For the converse take
\(K=\prod_t[0,Dw_tM_t/S]\), \(x_1=0\), \(f_t(x)=-M_t(x)_t\).
The method plays zero in coordinate \(t\) at round \(t\), giving
\(DS\) against the opposite corner. For \(S=0\), every play minimizes
its loss and constant losses attain zero regret.
\end{proof}

\section{Uniqueness of the optimal update}\label{sec:unique}

\begin{theorem}[Uniqueness]\label{thm:unique}
Let \(T\ge2\) and \(\mu\ge0\). A prescribed POFOM \(H\) satisfies
\(\W_T(H)=\Bs\) if and only if
\begin{equation}\label{eq:rows}
 h_{t,t}=\hs_t,\qquad h_{t,k}=0\quad(k<t),\qquad 1\le t<T.
\end{equation}
In particular, when \(\mu=0\), every optimal OGD schedule has
\(\eta_t=D/(L\sqrt T)\) for \(t=1,\ldots,T-1\).
The last row of \(H\) only determines \(x_{T+1}\) and is unrestricted.
\end{theorem}

\begin{figure}[!t]
\centering
\begin{tikzpicture}[font=\small, line cap=round, line join=round]
  \definecolor{tostep}{HTML}{0072B2}
  \definecolor{tograd}{HTML}{D55E00}
  \definecolor{tou}{HTML}{009E73}
  \tikzset{
    to step/.style={draw=tostep, line width=1.1pt, -{Stealth[length=2.2mm]}, shorten >=1.8pt},
    to grad/.style={draw=tograd, line width=0.9pt, -{Latex[open, length=2.2mm]}},
    to pt/.style={circle, fill=black, inner sep=0pt, minimum size=3.6pt},
    to u/.style={star, star points=5, star point ratio=2.25, fill=tou, inner sep=0pt, minimum size=8pt},
    to 3d/.style={x={(1.94cm,0cm)}, y={(.94cm,.88cm)}, z={(0cm,2.12cm)}},
  }
  \begin{scope}[x=1.9cm, y=1.9cm]
    \def\q{0.8}\def\ss{1.3}
    \draw[black!50, -{Stealth[length=1.6mm]}] (-0.15,0) -- (1.5,0) node[anchor=west, font=\footnotesize, inner sep=2pt] {};
    \draw[black!50, -{Stealth[length=1.6mm]}] (0,-0.15) -- (0,1.55) node[anchor=south, font=\footnotesize, inner sep=2pt] {$e_{t+1}$};
        \coordinate (X) at (0,0);
    \coordinate (UP) at (\q,0);
    \coordinate (UT) at (\q,\ss);
    \draw[black!70, line width=0.6pt] (UP) -- (UT) node[pos=0.4, anchor=west, inner sep=2pt, font=\footnotesize] {$s_{t+1}$};
    \draw[black!60, line width=0.5pt] (X) -- (UT) node[midway, sloped, above, inner sep=1.5pt, font=\footnotesize] {$\sqrt{q_t^2+s_{t+1}^2}$};
    \draw[to grad] (X) -- ($ (X)!-0.5cm!(UT) $) node[anchor=north east, inner sep=1pt] {$g_{t+1}$};
    \draw[decorate, decoration={brace, mirror, amplitude=3pt}] (0.02,-0.06) -- (\q-0.02,-0.06) node[midway, anchor=north, inner sep=5pt, font=\footnotesize] {$q_t$};
    \node[to pt] at (X) {};
    \node[circle, draw=black, fill=white, inner sep=0pt, minimum size=4pt] at (UP) {};
    \node[to pt] at (UT) {};
    \node[anchor=south east, inner sep=2pt] at (0,0.02) {$x_{t+1}$};
    \node[anchor=north west, inner sep=2pt] at (UP) {$u_t$};
    \node[anchor=south west, inner sep=1.5pt] at (UT) {$u_{t+1}$};
  \end{scope}
  \node[anchor=north, font=\small] at (1.3,-1.1) {(a) Undershoot};
  \begin{scope}[to 3d, xshift=5.1cm, yshift=-0.2cm]
    \def\sa{1.5}\def\sb{1.2}\def\sc{1}\def\g{0.25}
    \pgfmathsetmacro{\sag}{\sa+\g}
    \coordinate (P1) at (0,0,0);
    \coordinate (P2) at (\sag,0,0);
    \coordinate (P3) at (\sag,\sb,0);
    \coordinate (U)  at (\sa,\sb,\sc);
    \coordinate (Z1) at (\sa+1.07,0,0);
    \fill[tostep!13] (P1) -- (P2) -- (U) -- cycle;
    \fill[tostep!24] (P2) -- (P3) -- (U) -- cycle;
    \draw[black!63,line width=.52pt,dash pattern=on 2.7pt off 1.8pt]
      (0,0,0)--(\sa,0,0)--(\sa,\sb,0)--(0,\sb,0)--cycle
      (0,0,\sc)--(\sa,0,\sc)--(\sa,\sb,\sc)--(0,\sb,\sc)--cycle
      (0,0,0)--(0,0,\sc) (\sa,0,0)--(\sa,0,\sc)
      (\sa,\sb,0)--(\sa,\sb,\sc) (0,\sb,0)--(0,\sb,\sc);
    \node[above left,inner sep=1pt,font=\scriptsize] at (0,\sb,\sc) {$K_{\rm box}$};
    \draw[tostep!77!black, line width=0.65pt] (P1) -- (P2) -- (P3) (P1) -- (U) (P2) -- (U) (P3) -- (U);
    \draw[tostep!70, line width=0.5pt,densely dotted] (P1) -- (P3);
    \draw[tostep, line width=0.8pt, densely dashed, -{Stealth[length=2mm]}] (P1) -- (Z1);
    \draw[black!55, -{Stealth[length=1.5mm]}, shorten >=2.5pt, shorten <=2pt] (Z1) to[bend left=49] (P2);
    \node[anchor=west, font=\footnotesize, inner sep=2pt] at (Z1) {$z_1$};
    \draw[to step] (P2) -- (P3);
    \draw[decorate, decoration={brace, mirror, amplitude=2.5pt}] (\sa,0,-0.05) -- (\sag,0,-0.05) node[midway, anchor=north, inner sep=5pt, font=\footnotesize] {$\gamma$};
    \draw[to grad] (P3) -- ++({0.39*\g/sqrt(\g*\g+\sc*\sc)},0,{-0.39*\sc/sqrt(\g*\g+\sc*\sc)}) node[anchor=south west, inner sep=1.5pt] {$g_3$};
    \node[to pt] at (P1) {}; \node[to pt] at (P2) {}; \node[to pt] at (P3) {};
    \node[to u] at (U) {};
    \node[anchor=north, inner sep=3pt] at (P1) {$x_1=p_1=0$};
    \node[anchor=south west, inner sep=1pt,xshift=7pt,yshift=2pt,font=\footnotesize] at (P2) {$x_2$};
    \node[anchor=south west, inner sep=2pt] at (P3) {$x_3$};
    \node[anchor=south, inner sep=4pt] at (U) {$s$};
  \end{scope}
  \node[anchor=north, font=\small] at (7.65,-1.1) {(b) Overshoot};
\end{tikzpicture}
\caption{Two deviations from the optimal path. (a) A deficient row
leaves distance \(q_t\) to \(u_t\). The next side is fixed, so the
new target is at distance \(\sqrt{q_t^2+s_{t+1}^2}\).
(b) The dashed edges outline the original box. For \(T=3\) and
\(t_0=\sigma=1\), we replace it by the shaded convex hull of
\(x_1,x_2,x_3,s\). The proposal \(z_1\) now projects to \(x_2\),
a distance \(\gamma\) beyond the original face.}
\label{fig:deviations}
\end{figure}
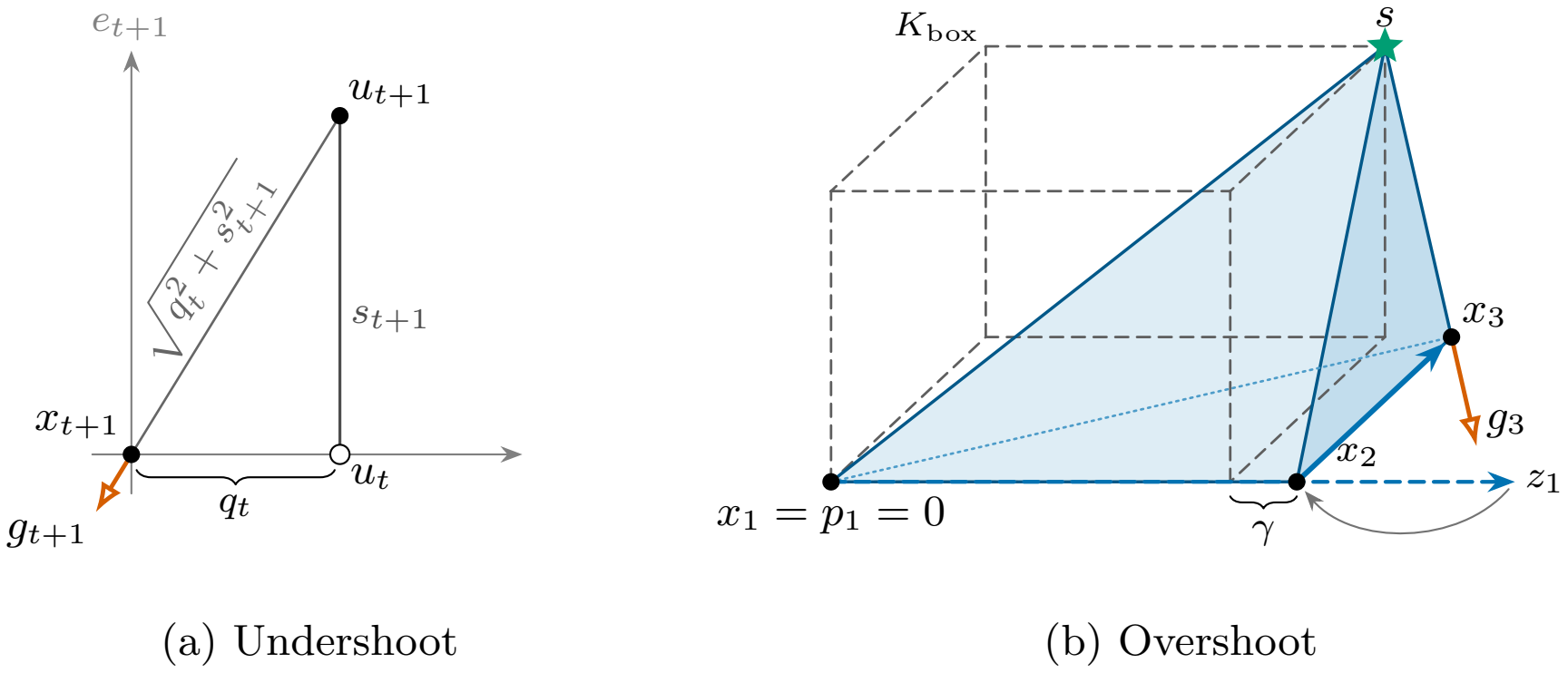

There are two ways to miss a target. If a coordinate falls short,
the next loss on the box detects the remaining distance
(\cref{lem:residual}). If an update goes too far, projection can
clip it back to the target, leaving no trace of the error. In
\cref{lem:overshoot} we change the domain to make this excess visible
to the final loss. \Cref{fig:deviations} illustrates both cases.

\subsection{Proof of uniqueness}
Write \(E=H-\operatorname{diag}(\hs)\). On the optimal box path
the gradients are \(-Le_k\). An error \(E_{t,k}\) therefore changes
coordinate \(k\) by \(LE_{t,k}\) before projection. A negative entry
can leave the new coordinate unfinished (\(k=t\)) or undo progress
in an earlier one (\(k<t\)). We call a row \(t<T\) with such an
entry \emph{deficient}. This definition lets us treat both kinds of
undershoot in a single calculation.

\begin{lemma}[Undershoot]\label{lem:residual}
If \(t\) is the first deficient row, then the instance of
\cref{lem:box} gives
\[
 \W_T(H)-\Bs\ge
 q_t^2\left(\frac{L}{\sqrt{q_t^2+s_{t+1}^2}+s_{t+1}}-\frac{\mu}{2}\right)>0.
\]
\end{lemma}
\begin{proof}
Suppose \(x_j=u_{j-1}\) and the previous gradients were \(-Le_k\).
Then \(g_j=-Le_j\) and \eqref{eq:pofom} gives
\[
 z_j=u_{j-1}+L\sum_{k\le j}h_{j,k}e_k
     =u_j+L\sum_{k\le j}E_{j,k}e_k.
\]
For \(j<t\) the last sum is coordinatewise nonnegative.
Clipping therefore returns \(u_j\). By induction \(x_{j+1}=u_j\)
for \(j<t\) and \(g_j=-Le_j\) for \(j\le t\).
At \(j=t\), the \(k\)th coordinate of \(z_t\) is
\(s_k+LE_{t,k}\) for \(k\le t\). Its shortfall after clipping is
\[
 s_k-(x_{t+1})_k
 =s_k-\min\{s_k,\max\{0,s_k+LE_{t,k}\}\}
 =\min\{s_k,L(-E_{t,k})_+\},
\]
where \(b_+=\max\{b,0\}\). The remaining coordinates are zero in
both \(u_t\) and \(x_{t+1}\). Squaring and summing gives
\[
 q_t^2=\norm{u_t-x_{t+1}}^2
 =\sum_{k\le t}\min\{s_k,L(-E_{t,k})_+\}^2>0.
\]
Use the summand with index \(t+1\) in \eqref{eq:boxgap}.
\end{proof}

\begin{samepage}
\begin{lemma}[Overshoot]\label{lem:overshoot}
Suppose all entries in the first \(T-1\) rows of \(E\) are
nonnegative, with at least one strictly positive entry. Let \(t_0<T\) be the first such nonzero row and choose
\(\sigma\le t_0\) with \(E_{t_0,\sigma}>0\).
For \(0<\gamma\le LE_{t_0,\sigma}\) satisfying
\(2s_\sigma\gamma+\gamma^2\le s_T^2\),
\begin{equation}\label{eq:overshoot}
 \W_T(H)-\Bs\ge
 L\left(\sqrt{s_T^2+\gamma^2}-s_T\right)
 -\frac{\mu}{2}(T-t_0)\gamma^2 .
\end{equation}
The right-hand side is positive for all sufficiently small \(\gamma>0\).
\end{lemma}
\end{samepage}
\begin{proof}
Keep the partial corners \(u_t\) from \cref{lem:box} and set
\[
 p_t=u_{t-1}+\gamma\one_{\{t>t_0\}}e_\sigma\quad(1\le t\le T),
 \qquad K=\conv\{p_1,\ldots,p_T,s\}.
\]
The points \(p_t\) are coordinatewise nondecreasing. Their largest
squared separation is
\(\norm{p_T-p_1}^2=\sum_{k<T}s_k^2+2s_\sigma\gamma+\gamma^2
\le\norm{s}^2\).
Also
\[
 \norm{p_t-s}^2=\sum_{k\ge t}s_k^2+\gamma^2\one_{\{t>t_0\}}
 \le\norm{s}^2,
\]
because the shifted points have \(t\ge2\) and \(\gamma\le s_T\le s_1\).
Thus the unused last coordinate allows the shift without exceeding \(D\).

Start at \(x_1=p_1=0\). Use \eqref{eq:quad} in every round with
\(g_t=-Le_t\) for \(t<T\) and \(g_T=L(p_T-s)/\norm{p_T-s}\).
Assume \(x_t=p_t\) for some \(t<T\). Since \(L\hs_t=s_t\),
\begin{align*}
 z_t
 &=p_t+L\sum_{k\le t}h_{t,k}e_k
  =p_t+s_te_t+L\sum_{k\le t}E_{t,k}e_k,\\
 p_{t+1}
 &=p_t+s_te_t+\gamma\one_{\{t=t_0\}}e_\sigma,\\
 z_t-p_{t+1}
 &=L\sum_{k\le t}E_{t,k}e_k-\gamma\one_{\{t=t_0\}}e_\sigma.
\end{align*}
Before \(t_0\) the difference is zero. For \(t\ge t_0\) it is
nonnegative by the choice of \(\gamma\) and vanishes for \(k>t\).
For \(k\le t\), every generator \(v\in\{p_1,\ldots,p_T,s\}\) satisfies
\[
 v_k\le s_k+\gamma\one_{\{k=\sigma\}}=(p_{t+1})_k.
\]
Thus every term in \(\ip{z_t-p_{t+1}}{v-p_{t+1}}\) is nonpositive.
By \eqref{eq:projchar}, \(x_{t+1}=p_{t+1}\), completing the induction.

Against \(s\) the linear terms are \(Ls_t\) for \(t<T\) and
\(L\sqrt{s_T^2+\gamma^2}\) in the last round. The shift adds
\(\mu\gamma^2/2\) to the quadratic penalty in each round after \(t_0\).
Summation and \eqref{eq:Bphi} give \eqref{eq:overshoot}. Dividing
the right-hand side by \(\gamma^2\) and taking \(\gamma\downarrow0\)
gives
\[
 \frac{L}{2s_T}-\frac{\mu}{2}(T-t_0)
 =\frac{\cs+\mu t_0}{2}>0 .
\]
\end{proof}

\begin{proof}[Proof of \cref{thm:unique}]
Under \eqref{eq:rows}, all played points coincide with those of OGD
at \(\hs\), so \cref{thm:minimax} applies. If \eqref{eq:rows}
fails, inspect the first \(T-1\) rows of \(E\). A negative entry
gives a strict gap by \cref{lem:residual}. Otherwise a positive
entry gives a strict gap by \cref{lem:overshoot}.
\end{proof}

\subsection{When the horizon is unknown}\label{sec:anytime}
A \emph{horizon-independent} schedule fixes one infinite sequence
of steps. An \emph{anytime} guarantee holds at every stopping round
\(T\) \cite[Section~1]{VernimmenGlineur2026}. We now write \(\Bs(T)\)
and \(\cs(T)\).

For \(\mu>0\), the box with harmonic sides \(L/(\mu t)\) fits
within the diameter bound precisely when
\[
 \kappa\ge\kappa_T,\qquad
 \kappa_T:=\Bigl(\sum_{t=1}^T t^{-2}\Bigr)^{1/2},
 \qquad \kappa=\mu D/L .
\]
Once the box is too large, each additional side shortens the
optimal first step.

\begin{corollary}[Optimality at two horizons]\label{cor:anytime}
Fix \(D,L,\mu\) and an infinite sequence of positive steps.
Its restrictions to two horizons \(2\le T<T'\) are both optimal
if and only if \(\mu>0\),
\(\kappa\ge\kappa_{T'}\), and
\(\eta_t=1/(\mu t)\) for \(1\le t<T'\).
Consequently a sequence optimal at all horizons exists precisely
when \(\kappa\ge\pi/\sqrt6\).
\end{corollary}
\begin{proof}
The first update is common, so \cref{thm:unique} forces
\(\cs(T)=\cs(T')\). This excludes \(\mu=0\), when
\(\cs(T)=L\sqrt T/D\). A positive shift cannot solve
\eqref{eq:shift} twice since each new round increases the sum.
Thus both shifts vanish, equivalently \(\kappa\ge\kappa_{T'}\)
by \cref{lem:cstar}. Now \cref{thm:unique} gives both directions.
Finally \(T=1\) imposes no condition and \(\kappa_T\uparrow\pi/\sqrt6\).
\end{proof}

By \cref{thm:unique}, the criterion extends to prescribed POFOMs
obtained by truncating one infinite lower triangular matrix \(H\).
The threshold is unchanged and the step condition becomes
\(h_{t,t}=1/(\mu t)\) for \(1\le t<T'\) and \(h_{t,k}=0\) for \(k<t<T'\).

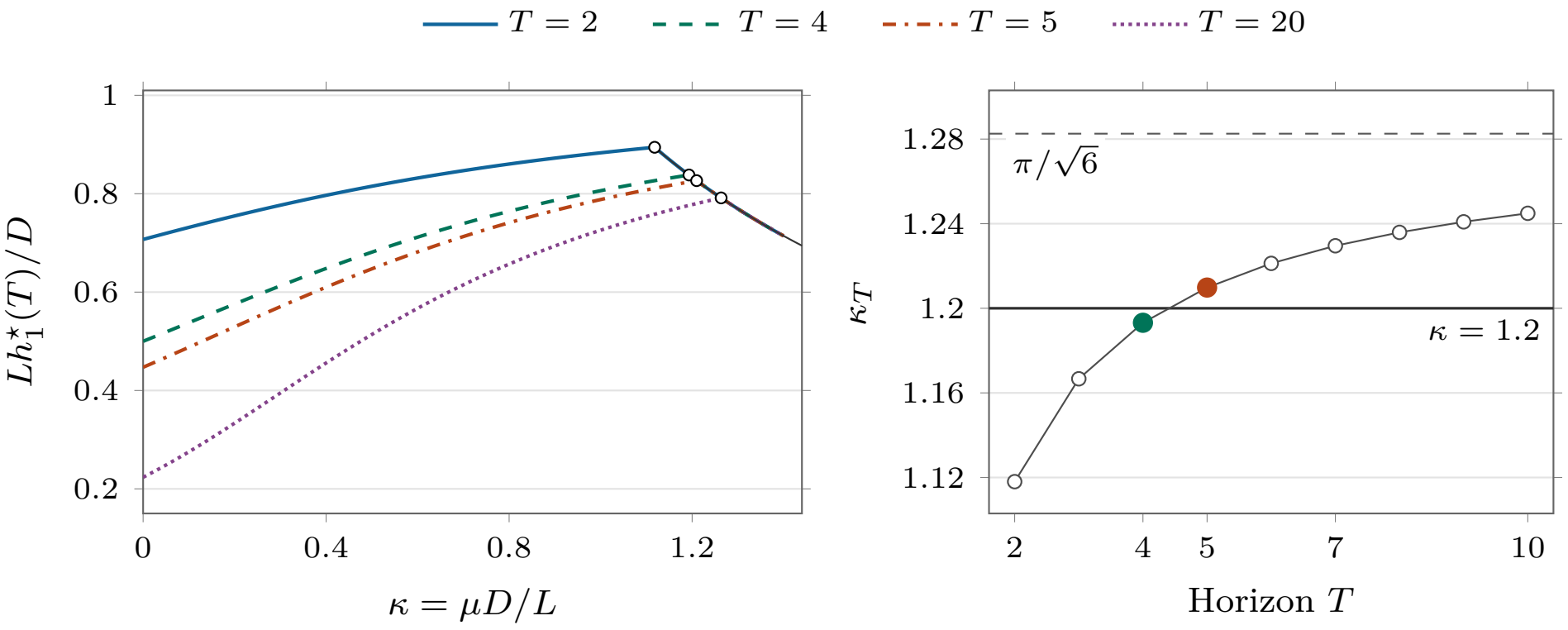
\begin{figure}[!htbp]
\centering
\begin{tikzpicture}
\definecolor{hblue}{HTML}{10659B}
\definecolor{hred}{HTML}{B74416}
\definecolor{hgreen}{HTML}{007458}
\definecolor{hviolet}{HTML}{84438B}
\pgfplotsset{common/.style={scale only axis,height=.26\textwidth,
  tick label style={font=\scriptsize},label style={font=\footnotesize},
  ymajorgrids,grid style={black!11},axis line style={black!60},
  tick align=outside,major tick length=2pt}}
\begin{axis}[common,name=stepcurves,width=.405\textwidth,
  xmin=0,xmax=1.44,ymin=.15,ymax=1.01,
  xtick={0,.4,.8,1.2},ytick={.2,.4,.6,.8,1},
  xlabel={$\kappa=\mu D/L$},ylabel={$Lh_1^\star(T)/D$},
  legend style={font=\scriptsize,draw=none,anchor=south,at={(1.1,1.08)},
     /tikz/every even column/.append style={column sep=10pt}},
  legend columns=4,legend cell align=left]
\addplot[hblue,thick] table[x=k,y=h2] {anytime.dat};
\addlegendentry{$T=2$}
\addplot[hgreen,thick,dashed] table[x=k,y=h4] {anytime.dat};
\addlegendentry{$T=4$}
\addplot[hred,thick,dashdotted] table[x=k,y=h5] {anytime.dat};
\addlegendentry{$T=5$}
\addplot[hviolet,thick,densely dotted] table[x=k,y=h20] {anytime.dat};
\addlegendentry{$T=20$}
\addplot[black!80,thin,domain=1.118034:1.44,samples=60,forget plot] {1/x};
\addplot[black,only marks,mark=*,mark options={fill=white},mark size=1.25pt,forget plot] table[x=k,y=h] {joins.dat};
\end{axis}
\begin{axis}[common,at={(stepcurves.south east)},anchor=south west,
 xshift=.115\textwidth,width=.347\textwidth,
 xmin=1.6,xmax=10.4,ymin=1.103,ymax=1.303,
 xtick={2,4,5,7,10},ytick={1.12,1.16,1.20,1.24,1.28},
 yticklabel style={/pgf/number format/fixed,/pgf/number format/precision=2},
 xlabel={Horizon $T$},ylabel={$\kappa_T$}]
\draw[black!65,dashed] (axis cs:1.6,1.28254983)--(axis cs:10.4,1.28254983);
\node[below right,fill=white,inner sep=1.5pt,font=\scriptsize] at (axis cs:1.85,1.281) {$\pi/\sqrt{6}$};
\draw[black!82,line width=.6pt] (axis cs:1.6,1.2)--(axis cs:10.4,1.2);
\addplot[black!70,thin,mark=*,mark size=1.55pt,mark options={fill=white}] table[x=T,y=k] {thresholds.dat};
\addplot[hgreen,only marks,mark=*,mark size=2.1pt] coordinates {(4,1.193151755)};
\addplot[hred,only marks,mark=*,mark size=2.1pt] coordinates {(5,1.209797963)};
\node[below left,font=\scriptsize,inner sep=2pt] at (axis cs:10.35,1.199) {$\kappa=1.2$};
\end{axis}
\end{tikzpicture}
\caption{Optimal first steps (left) and curvature thresholds (right).
The circles on the left mark where each curve joins \(1/\kappa\).
On the right, the harmonic schedule is optimal at \(\kappa=1.2\)
for points on or below the horizontal line.}
\label{fig:anytime}
\end{figure}

At \(\kappa=1.2\), for instance, the harmonic schedule is optimal
for \(T=2,3,4\). A fifth side makes the box too large, since
\(\kappa_4\simeq1.193<1.2<1.210\simeq\kappa_5\).
Thus the first step \(1/\mu\) is already too large for \(T=5\).
\Cref{fig:anytime} shows why a learner who has to take that step
before knowing \(T\) cannot be optimal at both \(T=4\) and \(T=5\).

Below the threshold, what does it cost to fix a single schedule?
For fixed \(\mu>0\), the excess over \(\Bs(T)\) can tend to zero. Choose the sides of an infinite
box so that the squared lengths sum to \(D^2\). Its first \(T\)
sides leave \(O(1/T)\) of the squared diameter unused.
Lengthening the first side by \(O(1/T)\) restores the full
diameter. By \eqref{eq:squares}, this costs only \(O(1/T^2)\).

\ifdim\pagetotal>.75\pagegoal\newpage\fi

\begin{samepage}
\begin{corollary}[Anytime bounds below the threshold]\label{cor:rates}
Let \(\kappa<\pi/\sqrt6\). The following bounds hold for every
\(T\ge1\).
\begin{enumerate}
\item If \(\mu>0\), let \(c_\infty>0\) be the unique shift such that
\(\sum_{j=1}^\infty L^2/(c_\infty+\mu j)^2=D^2\).
The schedule \(\eta_t=1/(c_\infty+\mu t)\) satisfies
\begin{equation}\label{eq:anygap}
 0\le \W_T(\eta)-\Bs(T)\le U_T(c_\infty)-\Bs(T)
 \le \frac{(c_\infty+\mu)^3 L^2}{8\mu^2(c_\infty+\mu T)^2}.
\end{equation}
\item If \(\mu=0\), the schedule \(\eta_t=D/(L\sqrt{2t})\)
satisfies \(\W_T(\eta)\le\sqrt2\,\Bs(T)=\sqrt2\,DL\sqrt T\).
\end{enumerate}
\end{corollary}
\end{samepage}

\begin{proof}
For \(\mu>0\) the series decreases continuously from
\(L^2\pi^2/(6\mu^2)>D^2\) to zero by comparison with
\(\sum_j L^2/(\mu j)^2\). Thus \(c_\infty\) exists and is unique.
Put \(v_j=L/(c_\infty+\mu j)\). The deficit in squared diameter after
\(T\) sides satisfies
\[
 \delta_T:=D^2-\sum_{j=1}^T v_j^2
 =\sum_{j>T}v_j^2
 \le\int_T^\infty\frac{L^2\,dx}{(c_\infty+\mu x)^2}
 =\frac{L^2}{\mu(c_\infty+\mu T)} .
\]

For the comparison in \eqref{eq:Bphi}, lengthen just the first
side to \(w_1=\sqrt{v_1^2+\delta_T}\) and put \(w_j=v_j\) for
\(2\le j\le T\). The learner's steps are unchanged. Since
\(\norm w=D\), only the first square in \eqref{eq:squares}
remains. By \eqref{eq:upper} and \eqref{eq:Bphi},
\[
 \W_T(\eta)-\Bs(T)
 \le U_T(c_\infty)-\Bs(T)\le U_T(c_\infty)-\Phi(w)
 =\frac{c_\infty+\mu}{2}(w_1-v_1)^2 .
\]
Since \(w_1-v_1=\delta_T/(w_1+v_1)\le\delta_T/(2v_1)\), this
gives \eqref{eq:anygap}. The lower bound is \cref{thm:minimax}.

For \(\mu=0\), the inverse steps \(a_t=1/\eta_t\) increase.
Bound each distance in \eqref{eq:identity} by \(D\) and use
\(\sum_{t=1}^T t^{-1/2}\le2\sqrt T\) to obtain
\[
 \Reg_T\le\frac{D^2a_T}{2}+\frac{L^2}{2}\sum_{t=1}^T\eta_t
 \le\sqrt2\,DL\sqrt T .
\]
\end{proof}

For fixed \(\mu>0\), \eqref{eq:anygap} gives logarithmic anytime
regret since \(\Bs(T)\le U_T(0)\le L^2(1+\log T)/(2\mu)\).
The \(O(T^{-2})\) estimate is not uniform as \(\mu\downarrow0\).
Indeed, comparing \(\sum_{j\ge1}(c_\infty/\mu+j)^{-2}=\kappa^2\)
with the integrals starting at \(1\) and \(0\) gives
\[
 \kappa^{-2}-1\le c_\infty/\mu\le\kappa^{-2}.
\]
Thus the \(T^{-2}\) decay in \eqref{eq:anygap} becomes apparent
only for \(T\) large compared with \(c_\infty/\mu\).
For shorter horizons it is better to evaluate the finite sum
in \eqref{eq:family}. At \(\kappa=0.1\) and \(T=100\),
\(U_T(c_\infty)-\Bs(T)\) is less than \(7.2\%\) of \(\Bs(T)\),
whereas the last bound is about \(4.05\,\Bs(T)\).

\subsection{Adaptive OGD steps}\label{sec:beyond}
\Cref{thm:unique} fixes the coefficients before play. What freedom
does the learner gain by waiting to see \(g_t\)?
If \(m_t=\norm{g_t}<L\), replacing \(m_t\) by \(L\) in
\eqref{eq:upper} leaves a slack of \(\hs_t(L^2-m_t^2)/2\).
A change in \(\eta_t\) can affect \(T-t\) subsequent plays.
We can adjust several steps if the slack in each round covers
the effect of that adjustment on all later plays.

\begin{proposition}[Adaptive stepsizes]\label{prop:adaptive}
Let \(T\ge2\). At each round \(t<T\), after observing
\(m_t=\norm{g_t}\), choose a positive OGD step \(\eta_t\) from the
available history so that
\[
 (T-t)(L+\mu D)m_t\,|\eta_t-\hs_t|
 \le\frac{\hs_t}{2}(L^2-m_t^2).
\]
Every such deterministic policy has worst-case regret \(\Bs\).
\end{proposition}
\begin{proof}
Run OGD at \(\hs\) from \(\bar x_1=x_1\) using the same vectors
\(g_t\) observed at the actual plays \(x_t\). These vectors need
not be subgradients at the reference points \(\bar x_t\). Write
\(\xi_t=\norm{x_t-\bar x_t}\) for \(1\le t\le T\) and
\(\omega_t=m_t|\eta_t-\hs_t|\) for \(t<T\). By nonexpansiveness,
\[
 \xi_{t+1}\le\norm{x_t-\bar x_t-(\eta_t-\hs_t)g_t}
 \le \xi_t+\omega_t.
\]
Since \(\xi_1=0\), the term \(\omega_j\) enters the bound for
each play after \(j\). Hence
\[
 \sum_{t=1}^T \xi_t\le\sum_{t=1}^T\sum_{j<t}\omega_j
 =\sum_{j=1}^{T-1}(T-j)\omega_j.
\]
Fix a best comparator \(u\) and define
\(\psi_t(x)=\ip{g_t}{x-u}-\mu\norm{x-u}^2/2\).
On \(K\), \(\norm{\nabla \psi_t(x)}\le L+\mu D\).
Apply \eqref{eq:model} at \(x_t\) and the identity
\eqref{eq:identity} at \(\bar x_t\), retaining the observed norms.
This gives
\begin{align*}
 \Reg_T
 &\le\sum_{t=1}^T \psi_t(\bar x_t)+(L+\mu D)\sum_{t=1}^T \xi_t\\
 &\le\Bs-\frac12\sum_{t=1}^T\hs_t(L^2-\norm{g_t}^2)
      +(L+\mu D)\sum_{j=1}^{T-1}(T-j)\omega_j\\
 &\le\Bs.
\end{align*}
The last inequality pairs each displacement with the slack from
the same round. The lower bound follows from \cref{thm:minimax}.
\end{proof}

Changing only \(\eta_{T-1}\) affects at most the last play \(x_T\). At any earlier round with
\(0<m_t<L\), the condition still permits a nonzero change in the step.
When \(m_t=L\) it forces \(\eta_t=\hs_t\), and when \(m_t=0\) the
choice of step has no effect.

\subsection{Accumulating quadratic models}\label{sec:models}
We now let the learner change the base point of its step.
Consider the quadratic lower model
\[
 \ell_j(y)=f_j(x_j)+\ip{g_j}{y-x_j}+\frac{\mu}{2}\norm{y-x_j}^2 .
\]
Why sum these models when the losses can be unrelated? Static regret
compares every play with the \emph{same} \(y\). Thus
\(\sum_{j\le t}\ell_j(y)\) bounds that comparator's cumulative loss
from below, whatever the next loss may be.

For \(c\) as in \eqref{eq:family}, let \(a_t=c+\mu t\) denote
the curvature of the regularized sum through round \(t\), starting
at \(a_0=c\). At round \(t\) consider the proposals
\[
 y_t=x_t-g_t/a_t,\qquad
 b_t=\argmin_{y\in\R^d}
 \left\{\frac c2\norm{y-x_1}^2+\sum_{j=1}^t \ell_j(y)\right\}
 =\frac{F_t}{a_t},
\]
where \(F_0=cx_1\) and \(F_t=F_{t-1}+\mu x_t-g_t\).
OGD projects \(y_t\). FTRL on the models \(\ell_j\) projects
\(b_t\), since the regularized sum has Hessian \(a_t I\).
It needs just one extra vector, \(F_t\). For \(\mu=0\) this gives
lazy projection, the Euclidean dual averaging step of \Cref{sec:classes}
\cite[Appendix~C.1]{WeibelEtAl2026}.

Let \(J_t\) be the minimum of the regularized sum over \(K\).
For FTRL, \(x_t\) attains \(J_{t-1}\). Moving a distance \(r\)
raises the previous objective by at least \(a_{t-1}r^2/2\).
Thus, as in \cite[Lemma~5]{McMahan2017},
\[
 J_t\ge J_{t-1}+f_t(x_t)
       +\min_{r\ge0}\{a_t r^2/2-\norm{g_t}r\}
     =J_{t-1}+f_t(x_t)-\frac{\norm{g_t}^2}{2a_t}.
\]
Since \(J_0=0\) and \(J_T\le cD^2/2+\sum_{t=1}^T f_t(u)\) for
\(u\in K\), summing gives \(U_T(c)\).

The proposals agree until projection changes a step. OGD then
continues from the projected point, while \(F_t\) retains the
displacement removed by projection. Mixing the proposals preserves
the bound even though \(x_t\) may no longer attain \(J_{t-1}\).

\begin{proposition}[Mixtures of the two proposals]\label{prop:mix}
At round \(t\) choose \(\lambda_t\in[0,1]\) as a deterministic
function of the available history and set
\begin{equation}\label{eq:mix}
 z_t=(1-\lambda_t)y_t+\lambda_t b_t,\qquad
 x_{t+1}=\Pi_K(z_t).
\end{equation}
For every admissible instance, \(\Reg_T\le U_T(c)\).
At \(c=\cs\) every such method attains the minimax value \(\Bs\).
\end{proposition}

\begin{proof}
The difference between the proposals is
\(a_t(b_t-y_t)=F_{t-1}-a_{t-1}x_t=:\zeta_t\), with \(\zeta_1=0\).
Let \(R_t=a_t(z_t-x_{t+1})\) be the scaled projection residual.
Substituting \eqref{eq:mix} gives
\[
 \zeta_{t+1}=(1-\lambda_t)\zeta_t+R_t,\qquad
 \Delta_t:=\zeta_{t+1}-\zeta_t=a_t(x_t-x_{t+1})-g_t .
\]

Fix a best comparator \(u\). To account for the part of each
residual retained in \(\zeta_t\), define
\(P(w)=\max_{v\in K}\ip{w}{v-u}\).
This quantity is nonnegative, and \(x_{t+1}\) attains the maximum
for \(R_t\) by \eqref{eq:projchar}. Hence
\begin{align*}
 P(\zeta_{t+1})&\le(1-\lambda_t)P(\zeta_t)+P(R_t)\\
 &\le P(\zeta_t)+\ip{R_t-\lambda_t \zeta_t}{x_{t+1}-u}
 =P(\zeta_t)+\ip{\Delta_t}{x_{t+1}-u}.
\end{align*}

This estimate lets us telescope the extra term in the OGD
calculation. Set \(V_t=a_{t-1}\norm{x_t-u}^2/2+P(\zeta_t)\).
Expanding the squared norms in
\(x_t-u-g_t/a_t=x_{t+1}-u+\Delta_t/a_t\) gives
\begin{align*}
 \ip{g_t}{x_t-u}-\tfrac\mu2\norm{x_t-u}^2
 &=\tfrac{a_{t-1}}2\norm{x_t-u}^2
   -\tfrac{a_t}2\norm{x_{t+1}-u}^2\\
 &\quad+\frac{\norm{g_t}^2-\norm{\Delta_t}^2}{2a_t}
       -\ip{\Delta_t}{x_{t+1}-u}\\
 &\le V_t-V_{t+1}+\frac{\norm{g_t}^2}{2a_t}.
\end{align*}
Sum over \(t\) and use \eqref{eq:model},
\(V_1=c\norm{x_1-u}^2/2\) and \(V_{T+1}\ge0\) to obtain the
bound. Both proposals have iterate coefficients summing to one,
so \eqref{eq:mix} is a projected span method.
\Cref{thm:minimax} gives the matching lower bound at \(c=\cs\).
\end{proof}

\begin{samepage}
\begin{remark}[The effect of retaining past gradients]\label[remark]{rem:memory}
Let \(T\ge3\), \(K=[0,D]\), \(x_1=0\) and \(c=\cs\).
Use \eqref{eq:quad} with \(g_1=L\) and \(g_2=-L\). The first proposal is \(-s_1\), so
\(x_2=0\). OGD now proposes \(y_2=s_2\), whereas the two gradients
cancel in \(F_2\), giving \(b_2=0\). Thus
\[
 x_3=(1-\lambda_2)s_2 .
\]
Every point of \([0,s_2]\) can therefore be the third play of
a minimax method.

To see why neither choice is always better, take \(T=3\),
\(\mu=0\) and linear losses. If \(g_3=L\), the accumulated model
saves \(Ls_2\) in regret compared with OGD. If \(g_3=-L\), OGD
saves exactly the same amount. The comparator is common to both
methods on each sequence. Retaining past gradients can change the
regret on an individual sequence, but cannot improve on \(\Bs\)
in the worst case.
\end{remark}
\end{samepage}

\section{Exact regret of every constant step for convex losses}\label{sec:constant}

\begin{lemma}[Scaling]\label{lem:scale}
Recall that \(\kappa=\mu D/L\). For every prescribed POFOM \(H\)
and every \(\mu\ge0\),
\begin{equation}\label{eq:scaling}
 \W_T(H;D,L,\mu)=DL\,\W_T((L/D)H;1,1,\kappa).
\end{equation}
\end{lemma}
\begin{proof}
Replace \(K,x_1,f_t\) by \(K/D,x_1/D,f_t(D\,\cdot)/(DL)\).
The selected gradients become \(g_t/L\) and the curvature becomes
\(\kappa\). Since \(\Pi_{K/D}(z/D)=\Pi_K(z)/D\), the rescaled matrix
\((L/D)H\) produces \(x_t/D\) in each round. Regret is divided by
\(DL\), and the transformation is reversible.
\end{proof}

For the rest of this section \(\mu=0\). There are two geometric thresholds.
If \(ThL<D\), even a straight path of \(T\) full steps cannot reach a
comparator at distance \(D\). If \(hL>D\), a single full step cannot
stay in \(K\). Between these thresholds a path can have diameter \(D\),
end at the comparator, and lose nothing to projection.

\begin{theorem}[Constant steps]\label{thm:constant}
Let \(T\ge1\), \(h>0\), \(b=hL/D\), and set
\[
 \phi(b)=\frac{\sqrt3\sqrt{4b^2-1}-1}{4b}\qquad(b\ge1).
\]
Then
\begin{equation}\label{eq:curve}
 \frac{\W_T(h\one)}{LD}=
 \begin{cases}
 T-\dfrac{T(T-1)}{2}b,&0<b\le1/T,\\[4pt]
 \dfrac{1}{2b}+\dfrac{Tb}{2},&1/T\le b\le1,\\[4pt]
 1+(T-1)\phi(b),&b\ge1.
 \end{cases}
\end{equation}
The three branches are attained in dimensions at most one, three and
two, respectively. The classical bound \eqref{eq:textbook} is sharp
if and only if \(1/T\le b\le1\).
\end{theorem}

\begin{proof}
By \eqref{eq:scaling} take \(D=L=1\), so the step is \(b\).
All lower bounds use linear losses and compare with zero.

\emph{Short paths, \(0<b\le1/T\).}
Let \(u\) be a best comparator. Apply \cref{lem:identity} at
\(v=x_1+Tb(u-x_1)\in K\). Since \(\norm{x_1-v}\le Tb\) and
\(\norm{v-u}\le1-Tb\), convexity gives
\[
 \Reg_T\le \sum_t\ip{g_t}{x_t-v}+\sum_t\ip{g_t}{v-u}
 \le \frac{(Tb)^2}{2b}+\frac{Tb}{2}+T(1-Tb).
\]
This is the first branch. On \(K=[0,1]\) take \(x_1=1\)
and \(g_t=1\) for all \(t\). The iterates \(1-(t-1)b\)
give equality.

\emph{Unprojected paths, \(1/T\le b\le1\).}
The upper bound is \eqref{eq:textbook}. To attain it, we seek a
path of \(T\) unit increments whose longest chord joins the endpoints
and has length \(1/b\). For \(T=1\) use the segment above.
For \(T\ge2\), start at \(Q_0=0\) in a plane and let \(Q_1,Q_2,\ldots\)
alternate between the two remaining vertices of an equilateral triangle
of side one. Put
\[
 \alpha=\frac{b^{-2}-1}{T^2-1},\qquad
 Z_k=\bigl(\sqrt{\alpha}\,k,\sqrt{1-\alpha}\,Q_k\bigr)\in\R^3 .
\]
Each increment has norm one and for \(i<j\),
\[
 \norm{Z_j-Z_i}^2\le\alpha(j-i)^2+1-\alpha
 \le b^{-2}=\norm{Z_T-Z_0}^2.
\]
Set \(g_t=Z_t-Z_{t-1}\) for \(t\le T\), \(x_t=b(Z_T-Z_{t-1})\)
for \(t\le T+1\), and \(K=\conv\{x_1,\ldots,x_{T+1}\}\).
Then \(\diam(K)=\norm{x_1}=1\), every update lands in \(K\),
and \(x_{T+1}=0\). The identity at zero gives the middle branch.

\emph{Long steps, \(b\ge1\).}
We first construct the extremal triangle, then use its geometry to
choose a multiplier for the upper bound. Take an equilateral triangle
\(K\) of side one with one vertex at zero. Start at either nonzero
vertex. To move from the current vertex \(x\) to the other nonzero
vertex \(y\) as in \cref{fig:triangle}, use \(\ip{x}{y}=1/2\)
and choose a unit
gradient \(g=(x-\lambda y)/A\) so that \(x-bg-y\) is orthogonal to
\(y\). These two requirements give
\begin{equation}\label{eq:triangleparams}
 A=\frac{\sqrt3\,b}{\sqrt{4b^2-1}},\qquad
 \lambda=\frac{1+A/b}{2},\qquad A^2=1-\lambda+\lambda^2.
\end{equation}
In fact,
\[
 x-bg-y=-(b/A-1)(x-y/2).
\]
Since \(b\ge A\), the inner product of this vector with \(-y\)
is zero and with \(x-y\) is nonpositive. Thus the projection is
\(y\) by \eqref{eq:projchar}. Use this construction for \(t<T\)
and take \(g_T=x_T\). The first \(T-1\) rounds each contribute
\(\ip{g}{x}=(2-\lambda)/(2A)=\phi(b)\) against zero, and the last
contributes one.

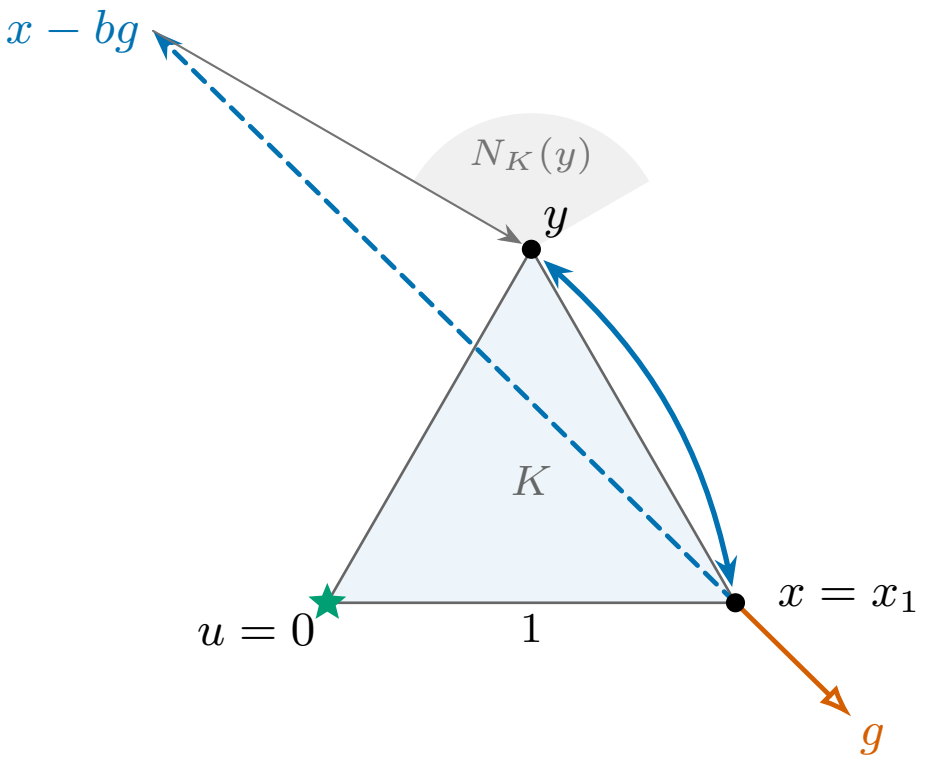
\begin{figure}[tbp]
\centering
\begin{tikzpicture}[font=\small, line cap=round, line join=round, x=2.7cm, y=2.7cm]
  \definecolor{trstep}{HTML}{0072B2}
  \definecolor{trgrad}{HTML}{D55E00}
  \definecolor{tru}{HTML}{009E73}
  \coordinate (O) at (0,0);
  \coordinate (A) at (1,0);
  \coordinate (B) at (0.5,0.8660254);
  \coordinate (Z) at (-0.4270510,1.4012585);   
  \fill[trstep!7] (O) -- (A) -- (B) -- cycle;
  \draw[black!60, line width=0.5pt] (O) -- (A) -- (B) -- cycle;
  \fill[black!6] (B) -- ++(150:0.9cm) arc[start angle=150, end angle=30, radius=0.9cm] -- cycle;
  \node[font=\scriptsize, black!55] at ($(B)+(90:0.62cm)$) {$N_K(y)$};
  \draw[trgrad, line width=0.9pt, -{Latex[open, length=2.2mm]}] (A) -- ++(0.2854102,-0.2802517) node[anchor=north west, inner sep=1pt] {$g$};
  \draw[trstep, line width=0.9pt, densely dashed, -{Stealth[length=2mm]}] (A) -- (Z) node[anchor=east, inner sep=2pt] {$x-bg$};
  \draw[black!55, -{Stealth[length=1.6mm]}, shorten >=2pt] (Z) -- (B);
  \draw[trstep, line width=1.0pt, {Stealth[length=2mm]}-{Stealth[length=2mm]}, shorten >=3pt, shorten <=3pt] (A) to[bend right=18] (B);
  \node[circle, fill=black, inner sep=0pt, minimum size=3.6pt] at (A) {};
  \node[circle, fill=black, inner sep=0pt, minimum size=3.6pt] at (B) {};
  \node[star, star points=5, star point ratio=2.25, fill=tru, inner sep=0pt, minimum size=7.5pt] at (O) {};
  \node[anchor=north east, inner sep=2pt] at (O) {$u=0$};
  \node[anchor=north west, inner sep=2pt] at ($(A)+(0.075,0.07)$) {$x=x_1$};
  \node[anchor=south west, inner sep=2pt] at (B) {$y$};
  \node[font=\footnotesize, black!60] at (0.5,0.3) {$K$};
  \path (O) -- (A) node[midway, anchor=north, inner sep=2pt, font=\footnotesize] {$1$};
\end{tikzpicture}
\caption{A long step with \(D=L=1\) and \(b=2\). The residual
\(x-bg-y\) lies on the boundary of the normal cone at \(y\).
The iterates alternate between the two nonzero vertices. In the last round
the gradient points directly away from the comparator.}
\label{fig:triangle}
\end{figure}

For the converse, translate a best comparator to zero. On any round
\(t<T\), write \(x=x_t\), \(y=x_{t+1}\), \(g=g_t\).
The norms of \(x,y,x-y,g\) are at most one, and projection against
zero gives \(b\ip{g}{y}\le\ip{x-y}{y}\). Set
\(\beta=\lambda^2/(2A)\), retaining \eqref{eq:triangleparams}.
Split \(x=(x-\lambda y)+\lambda y\). Young's inequality on the
first term and projection on the second give
\begin{align*}
 \ip{g}{x}
 &\le\frac A2+\frac{\norm{x-\lambda y}^2}{2A}
       +\frac{\lambda}{b}\ip{x-y}{y}\\
 &=\frac A2+\beta(\norm{x}^2-\norm{y}^2)
  +\frac{(1-\lambda)^2}{2A}\norm{x}^2
  +\frac{\lambda(1-\lambda)}{A}\norm{x-y}^2\\
 &\le\phi(b)+\beta(\norm{x}^2-\norm{y}^2).
\end{align*}
The equality uses \(A/b=2\lambda-1\). In the last step,
\(1/2\le\lambda\le1\), so the final two squared norms can be
bounded by one. Their coefficients plus \(A/2\) sum to
\((2-\lambda)/(2A)\).

The potential telescopes up to round \(T-1\). Write \(r=\norm{x_T}\).
Since \(A\ge\lambda\), we have \(0\le\beta\le1/2\), and hence
\[
 \Reg_T\le\sum_t\ip{g_t}{x_t}
 \le(T-1)\phi(b)+\beta(1-r^2)+r
 \le(T-1)\phi(b)+1 .
\]
The last inequality follows from \(\beta(1+r)\le1\).

Finally, the segment and triangle attain the worst case in their
respective ranges. When \(b<1/T\) the segment trajectory falls short
of zero, and when \(b>1\) a step of length \(b\) leaves the triangle.
Thus the equality conditions of \eqref{eq:upper} exclude equality
in \eqref{eq:textbook} in both open outer ranges.
\end{proof}

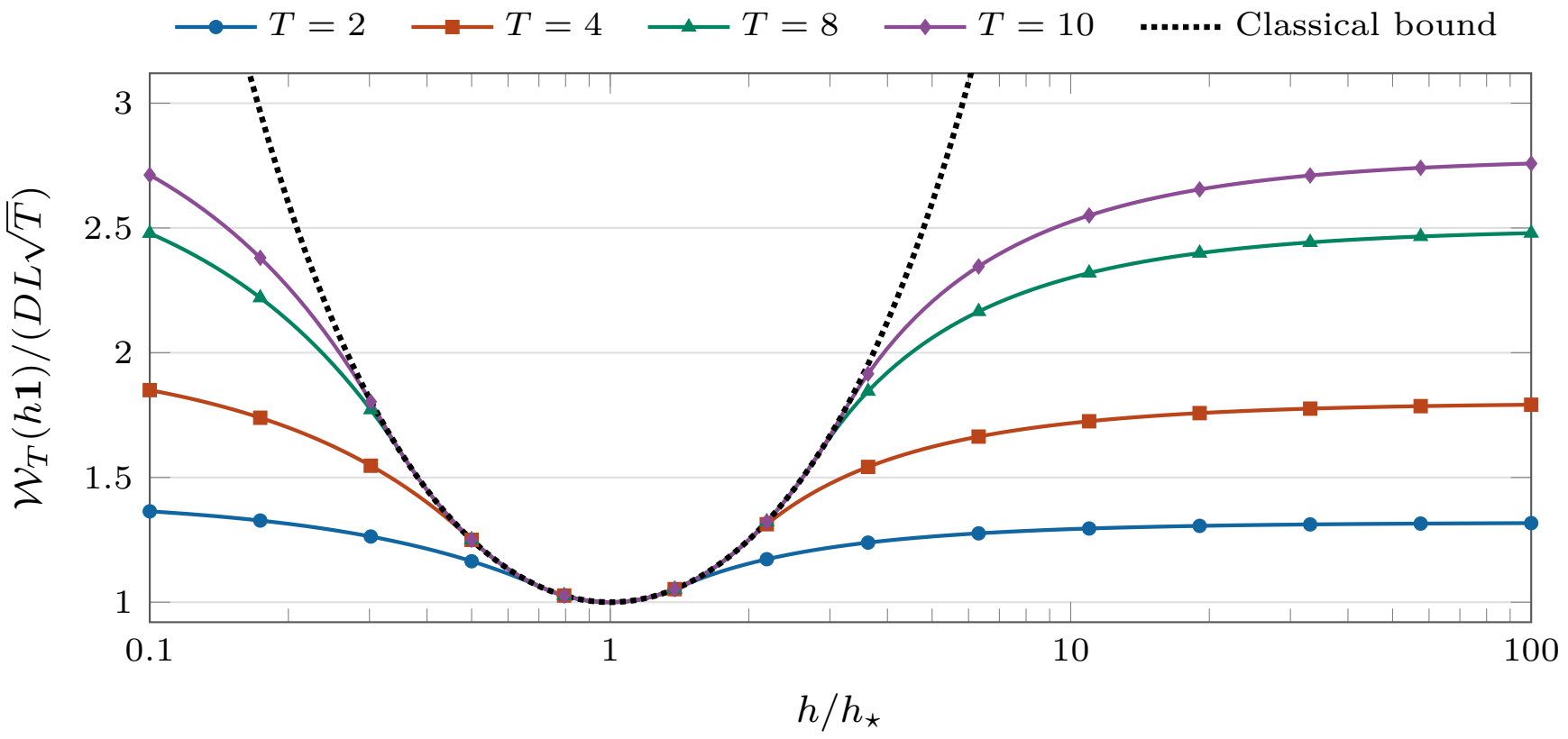
\begin{figure}[!t]
\centering
\begin{tikzpicture}
\definecolor{bluec}{HTML}{1165A0}
\definecolor{redc}{HTML}{BB451B}
\definecolor{greenc}{HTML}{008461}
\definecolor{purplec}{HTML}{8C4B95}
\begin{axis}[width=.90\textwidth,height=.431\textwidth,
    xmode=log,xmin=.1,xmax=100,ymin=.92,ymax=3.12,
    xlabel={$h/h_\star$},ylabel={$\mathcal W_T(h\mathbf 1)/(DL\sqrt T)$},
    xtick={0.1,1,10,100},xticklabels={$0.1$,$1$,$10$,$100$},
    ytick={1,1.5,2,2.5,3},ymajorgrids,grid style={black!12},
    tick label style={font=\scriptsize},label style={font=\footnotesize},
    legend style={font=\scriptsize,draw=none,at={(.5,1.02)},anchor=south,
      /tikz/every even column/.append style={column sep=7pt}},
    legend columns=5,legend cell align=left,axis line style={black!65},
    mark repeat=12,mark size=1.1pt]
\addplot[bluec,thick,mark=*] table[x=r,y=T2] {curves.dat};
\addlegendentry{$T=2$}
\addplot[redc,thick,mark=square*] table[x=r,y=T4] {curves.dat};
\addlegendentry{$T=4$}
\addplot[greenc,thick,mark=triangle*] table[x=r,y=T8] {curves.dat};
\addlegendentry{$T=8$}
\addplot[purplec,thick,mark=diamond*] table[x=r,y=T10] {curves.dat};
\addlegendentry{$T=10$}
\addplot[black,densely dotted,very thick] table[x=r,y=classic] {curves.dat};
\addlegendentry{Classical bound}
\end{axis}
\end{tikzpicture}
\caption{Exact regret for constant steps on a logarithmic horizontal
axis. Each curve meets the classical bound (dotted) throughout
\(1/\sqrt T\le h/h_\star\le\sqrt T\).}
\label{fig:curves}
\end{figure}

\subsection{Rescaling all steps}
Near \(h_\star\), \cref{fig:curves} is symmetric about \(h/h_\star=1\)
on the logarithmic scale. How far does this symmetry extend?

\begin{samepage}
\begin{corollary}[Reciprocal changes of the constant step]\label{cor:rescale}
Let \(T\ge2\) and \(h_\star=D/(L\sqrt T)\). For
\(1\le r\le\sqrt T\),
\begin{equation}\label{eq:uniformcost}
 \W_T(rh_\star\one)=\W_T((h_\star/r)\one)
 =DL\sqrt T\left(1+\frac{(r-1)^2}{2r}\right).
\end{equation}
For \(r>\sqrt T\), the larger step has strictly smaller worst-case
regret than the smaller step.
\end{corollary}
\end{samepage}
\begin{proof}
For \(r\le\sqrt T\), both steps lie in the middle range of
\eqref{eq:curve}. Dividing their regret by \(DL\sqrt T\) gives
\((r+1/r)/2\) in both cases. For \(r>\sqrt T\) put \(b=r/\sqrt T>1\).
In units of \(LD\), the larger step gives \(1+(T-1)\phi(b)\)
and the smaller gives \(1+(T-1)(1-1/(2b))\). Now
\(\phi(b)<1-1/(2b)\), since both sides of
\(\sqrt{3(4b^2-1)}<4b-1\) are positive and
\[
 (4b-1)^2-3(4b^2-1)=4(b-1)^2>0 .
\]
\end{proof}

For example, if \(T\ge4\), doubling or halving \(h_\star\)
increases worst-case regret by exactly \(25\%\). For small
\(\epsilon>0\), increasing every step by a factor \(1+\epsilon\)
costs only \(O(\epsilon^2)\) in regret.

\subsection{Changing just one step}
Increasing just the first step or the step producing \(x_T\)
can have a first-order cost. The next result gives both costs.

\begin{samepage}
\begin{proposition}\label{prop:kink}
Let \(0\le\epsilon\le\sqrt T-1\) and let \(\eta^{(j)}\) agree with
\(h_\star\one\) except at \(j\), where the step is
\((1+\epsilon)h_\star\). Then
\begin{align}
 \W_T(\eta^{(1)})&=DL\sqrt T+\epsilon\,\frac{DL}{2\sqrt T}
 &&(T\ge3),\label{eq:first}\\
 \W_T(\eta^{(T-1)})&=DL\sqrt T+\epsilon\,\frac{DL}{\sqrt T}
 &&(T\ge4).\label{eq:last}
\end{align}
\end{proposition}
\end{samepage}
\begin{proof}
For \eqref{eq:first}, the steps are nonincreasing. All distance
coefficients in \eqref{eq:identity} are therefore nonnegative.
Bounding the distances by \(D\) gives
\(D^2/(2h_\star)+(L^2/2)\sum_t\eta^{(1)}_t\), as claimed.

For \eqref{eq:last}, take \(\eta_T=\eta_{T-1}\) in the analysis,
since the last update leaves regret unchanged. The only change in
inverse steps occurs at \(T-1\), so \eqref{eq:identity} gives
\[
 \Reg_T\le\frac{\norm{x_1-u}^2}{2h_\star}
 -\frac{\epsilon\,\norm{x_{T-1}-u}^2}{2(1+\epsilon)h_\star}
 +\frac{(T+2\epsilon)h_\star L^2}{2}.
\]
This gives the upper bound in \eqref{eq:last} even for \(T=3\).
For \(\epsilon>0\), equality requires \(\norm{x_1-u}=D\) and
\(x_{T-1}=u\). At \(T=3\) this is impossible since
\(\norm{x_2-x_1}\le h_\star L<D\), so the bound is strict
by attainment (\cref{prop:pep}).

For matching examples put \(s_0=h_\star L\) and
\(\ell=(1+\epsilon)s_0\le D\). We construct a path of \(m\)
ordinary steps from \(Y\) to zero. Take \(m=T-1\) for the first
formula and \(m=T-2\) for the second. In both cases \(m\ge2\) and
\(m\le T\le m^2\). For orthonormal \(f,e_1,\ldots,e_m\), set
\[
 \alpha=\frac{T-m}{m^2-m},\qquad
 v_i=\sqrt\alpha\,f+\sqrt{1-\alpha}\,e_i,\qquad
 y_j=s_0\sum_{i=j}^m v_i,\qquad Y=y_1.
\]
Then \(\norm{Y}=D\). The increments have nonnegative pairwise
inner products, so every chord has length at most \(D\).
The \(m\) steps with gradients \(Lv_i\) contribute
\(D^2/(2h_\star)+mh_\star L^2/2\) against zero, by
\eqref{eq:identity}.

To add the exceptional step choose a fresh orthogonal unit vector
\(e\) and put
\[
 a=\frac{\ell^2}{2D^2},\qquad
 z=(1-a)Y+D\sqrt{2a-a^2}\,e.
\]
Then \(\norm{z}=D\) and \(\norm{z-Y}=\ell\).
Every prefix or tail sum \(y\) of the increments \(s_0v_i\) satisfies
\(\ip{Y}{y}\ge\norm y^2\), so
\[
 \norm{z-y}^2\le D^2-(1-2a)\norm y^2\le D^2.
\]
In each example take the convex hull of all specified points and
linear losses with the indicated gradients.

For \eqref{eq:first} start at \(z\) with \(g_1=L(z-Y)/\ell\).
The first step reaches \(Y\) and contributes \(L\ell/2\).
Follow the ordinary path to zero. For \eqref{eq:last} take the ordinary
path first, then append \(w=Y-z\). The domain still has diameter
\(D\) because \(\norm{w-y_j}=\norm{z-(Y-y_j)}\) and \(Y-y_j\) is
a prefix sum. Use \(g_{T-1}=-Lw/\ell\) and \(g_T=Lw/\ell\).
The last two rounds contribute zero and \(L\ell\). Adding the contribution of the ordinary path proves both formulas.
\end{proof}

For \(T=2\) only the first step affects regret, so \eqref{eq:curve}
already describes every schedule. For \(T\ge3\),
\eqref{eq:first} gives a positive right derivative at an interior
minimum, so \(\W_T\) is not differentiable at \(h_\star\one\) even though
its restriction to constant steps is smooth there.

The quadratic upper bound for a common perturbation also extends
to positive curvature. For any \(\mu\ge0\) with \(\cs>0\),
varying the shift in \eqref{eq:family} gives
\[
 0\le\W_T(h(c))-\Bs\le U_T(c)-U_T(\cs)
 =O((c-\cs)^2)
\]
by \eqref{eq:upper} and \(U_T'(\cs)=0\).

\section{Open questions}\label{sec:conclusion}

\subsection{Dimension}
The box in \cref{lem:box} uses \(T\) dimensions. For convex losses,
every constant step has a worst case in at most three. When \(T=k^2\),
even a segment suffices for \(h_\star\). Start at zero in \([0,D]\),
use gradient \(-L\) for \(k\) rounds, then alternate \(L,-L\).
The path reaches \(D\) after \(k\) steps and returns there after each
pair, so \eqref{eq:upper} is tight against \(D\). Can a nonconstant schedule beat \(\Bs\) in a fixed dimension below \(T\)?

\subsection{Uniform Lipschitz bounds}\label{sec:lip}
Let \(B_{\rm Lip}\) be the minimax value over projected span methods
when, in addition to the feedback condition in \Cref{sec:setting},
every \(f_t\) is \(L\)-Lipschitz on \(K\). For \(\mu=0\) the
linear losses on the cube give \(B_{\rm Lip}=\Bs\). For \(\mu>0\)
uniform Lipschitz continuity restricts even the diameter. Indeed,
for distinct \(x,y\in K\) with \(f(x)\ge f(y)\) and
\(z=(1-\theta)x+\theta y\), \(0<\theta<1\), we have
\[
 L\theta\norm{x-y}\ge f(x)-f(z)
 \ge \tfrac\mu2\theta(1-\theta)\norm{x-y}^2.
\]
Dividing by \(\theta\norm{x-y}\) and letting \(\theta\downarrow0\)
gives \(\mu\diam(K)\le2L\).

We can enforce the uniform bound by shrinking the box and reducing
the gradient norms in the same proportion.

\begin{proposition}\label{prop:lip}
For \(\mu>0\) and \(\kappa_T\) as in \Cref{sec:anytime},
\[
 \frac{\Bs}{(1+\min\{\kappa,\kappa_T\})^2}
 \le B_{\rm Lip}\le\Bs .
\]
\end{proposition}
\begin{proof}
The upper bound follows from \cref{thm:minimax}. For the lower bound,
let \(\tau=(1+\min\{\kappa,\kappa_T\})^{-1}\).
Apply \cref{lem:box} with \(\tau D,\tau L\) in place of \(D,L\)
and the same \(\mu\). This multiplies \(U_T(c)\) by \(\tau^2\)
for every \(c\), leaving \(\cs\) unchanged and scaling the sides to
\(\tau s_j\). Since \(\norm s\le D\) and \(s_j\le L/(\mu j)\),
each loss \eqref{eq:quad} in this construction satisfies
\[
 \norm{\nabla f_t(y)}\le\tau L+\mu\tau\norm s
 \le\tau L(1+\min\{\kappa,\kappa_T\})=L\qquad(y\in K).
\]
The box therefore forces regret at least \(\tau^2\Bs\) in the
uniformly Lipschitz game.
\end{proof}
In particular \(B_{\rm Lip}\ge\Bs/(1+\pi/\sqrt6)^2\) for all
\(\kappa\), and \(B_{\rm Lip}\ge(1-\kappa)^2\Bs\) for \(\kappa<1\).
Does equality \(B_{\rm Lip}=\Bs\) persist for positive curvature?

\subsection{Unknown horizon}
For \(\kappa<\pi/\sqrt6\), no single OGD schedule is optimal
at all horizons (\cref{cor:anytime}). \Cref{cor:rates} bounds
the cost of using one schedule. What is the smallest
possible value of \(\sup_{T\ge1}\W_T(\eta)/\Bs(T)\) over infinite
positive stepsize sequences \(\eta\)?

\subsection{Distributed online gradient descent}
Suppose agents start at the same point and update by
\(x_{i,t+1}=\Pi_K(\sum_j W_{ij}x_{j,t}-\eta_t g_{i,t})\),
where \(W\) is a fixed doubly stochastic mixing matrix. Each
agent \(i\) observes its own loss and subgradient \(g_{i,t}\)
under the assumptions of \Cref{sec:setting}. Compare the agents'
average cumulative loss with that of the best common fixed
decision. Identical losses and feedback at all agents
recover the single-agent lower bound. How do the optimal steps
and exact worst-case regret depend on \(W\) when local losses differ?

\clearpage
\appendix
\section{An exact performance estimation problem}\label[appendix]{app:pep}

We extend \cite[Appendix~C.2]{WeibelEtAl2026} to positive OGD
schedules and \(\mu\ge0\). For fixed coefficients in \eqref{eq:span},
replacing each loss by \eqref{eq:quad} preserves the plays and makes
\eqref{eq:model} tight for every comparator. Translate the comparator
to \(x_\star=0\). For \(I=\{\star,1,\ldots,T+1\}\) and OGD residuals
\(r_t=x_t-\eta_tg_t-x_{t+1}\), the constraints are
\begin{equation}\label{eq:geometric}
 \norm{x_i-x_j}^2\le D^2,\quad \norm{g_t}^2\le L^2,\quad
 \ip{r_t}{x_j-x_{t+1}}\le0
\end{equation}
for \(i,j\in I\) and \(1\le t\le T\).
Conversely \(K=\conv\{x_i:i\in I\}\) realizes these projections
by \eqref{eq:projchar}. Other prescribed updates in \eqref{eq:span}
change only the formula for \(r_t\).

Let \(n=2T+1\), \(V=[x_1\ \cdots\ x_{T+1}\ g_1\ \cdots\ g_T]\)
and \(G=V^\top V\). Hats denote coefficient vectors, so that
\(V\hat x_i=x_i\), \(V\hat g_t=g_t\) and \(V\hat r_t=r_t\).
For the canonical basis in \(\R^n\), set \(\hat x_\star=0\), \(\hat x_i=e_i\) for \(1\le i\le T+1\),
\(\hat g_t=e_{T+1+t}\), and \(\hat r_t=\hat x_t-\hat x_{t+1}-\eta_t \hat g_t\).
Write \(\mathcal S(a,b)=(ab^\top+ba^\top)/2\) and
\(A\bullet B=\tr(A^\top B)\). Define
\begin{align*}
 A_{ij}&=(\hat x_i-\hat x_j)(\hat x_i-\hat x_j)^\top,&
 B_t&=\hat g_t\hat g_t^\top,\\
 N_{tj}&=\mathcal S(\hat r_t,\hat x_j-\hat x_{t+1}),&
 C&=\sum_t\left(\mathcal S(\hat g_t,\hat x_t)-\frac\mu2\hat x_t\hat x_t^\top\right).
\end{align*}

\begin{proposition}\label{prop:pep}
The worst-case regret \(\W_T(\eta)\) is the attained value of
\begin{equation}\label{eq:primal}
 \max_{G\succeq0} C\bullet G\quad\text{subject to}\quad
 A_{ij}\bullet G\le D^2,\quad B_t\bullet G\le L^2,\quad
 N_{tj}\bullet G\le0,
\end{equation}
where \(i<j\) in the order of \(I\) for the diameter constraints.
An extremal instance exists in dimension at most \(2T+1\).
There is no duality gap. For \(\eta=h(c)\), the dual admits a
feasible point of value \(U_T(c)\), optimal at \(c=\cs\).
\end{proposition}
\begin{proof}
Factor a feasible \(G=V^\top V\) with at most \(n\) rows.
The constraints give \eqref{eq:geometric}, so the hull and quadratic
losses realize \(C\bullet G\) against zero. Actual regret can only
be larger. Conversely any instance translated by a best comparator
gives a feasible objective at least its regret by \eqref{eq:model}.
The feasible set contains zero and is closed and bounded, since the
diagonals are bounded and \(|G_{ij}|^2\le G_{ii}G_{jj}\).

The dual minimizes \(D^2\sum_{i<j}\alpha_{ij}+L^2\sum_t\beta_t\)
over nonnegative multipliers satisfying
\[
 S=\sum_{i<j}\alpha_{ij}A_{ij}
 +\sum_t\beta_t B_t+\sum_{t,j}\lambda_{tj}N_{tj}-C\succeq0 .
\]
Since \(\sum_{j=1}^{T+1}A_{\star j}+\sum_t B_t=I_n\), taking
large equal weights on these matrices and unit weights on the
others gives \(S\succ0\). Strong duality follows by Slater's theorem.

For \(\eta=h(c)\), set \(\alpha_{\star1}=c/2\), \(\beta_t=h_t(c)/2\),
\(\lambda_{t\star}=1/h_t(c)\) and all other multipliers to zero.
Expanding as in \cref{lem:identity} at \(v=0\) gives
\[
 S=\frac{\hat x_{T+1}\hat x_{T+1}^\top}{2h_T(c)}
 +\sum_t\frac{\hat r_t\hat r_t^\top}{2h_t(c)}\succeq0 .
\]
This gives \(U_T(c)\), optimal at \(\cs\) by \cref{thm:minimax}.
For \(\mu=0\) the certificate is optimal exactly for
\(D/(LT)\le h\le D/L\) by \cref{thm:constant}.
\end{proof}

\clearpage
\section*{Acknowledgments}
Erwan Meunier thanks Geovani Nunes Grapiglia and Kenza Bouzid
for the questions and discussions that motivated the extension
of this work to strongly convex losses. He also thanks his office
mate, Anthony Couture, and Pierre Vernimmen for their advice on
the use of AI and for many fruitful scientific discussions.

\section*{Disclosure on AI Use}
The ideas behind the main result, \cref{thm:minimax}, originated
with the authors. The authors used OpenAI's ChatGPT and Codex
to help develop and revise the manuscript, work out mathematical
arguments, prepare figures, check references, and write and run
the code for the numerical experiments. They also used Google Deep
Review for feedback on drafts. The authors assume responsibility
for all content.

\end{document}